\documentclass[10pt]{article}
\usepackage[T1]{fontenc}
\usepackage{arxiv}

\usepackage{graphicx,booktabs,amsmath,xcolor}
\usepackage{amssymb,array}
\usepackage{hyperref}
\usepackage{xcolor}
\usepackage{listings}
\definecolor{codebg}{HTML}{F7F8FA}
\definecolor{codeborder}{HTML}{E1E4E8}
\definecolor{codekw}{HTML}{005CC5}
\definecolor{codestr}{HTML}{032F62}
\definecolor{codecmt}{HTML}{6A737D}

\lstdefinestyle{codeblock}{
  backgroundcolor=\color{codebg},
  basicstyle=\ttfamily\footnotesize,
  keywordstyle=\color{codekw}\bfseries,
  stringstyle=\color{codestr},
  commentstyle=\color{codecmt}\itshape,
  breaklines=true,
  columns=fullflexible,
  keepspaces=true,
  frame=single,
  rulecolor=\color{codeborder},
  framesep=6pt,
  xleftmargin=6pt,
  xrightmargin=6pt,
  aboveskip=8pt,
  belowskip=8pt
}
\definecolor{navy}{HTML}{012B51}
\newcommand{\brand}{\mbox{\textcolor{navy}{\textbf{\textit{Uni-Parser}}}}}
\newcommand{\demo}{https://uniparser.dp.tech/}
\newcommand{\model}{MolParser-2-Evo}
\title{\textit{MolParser-2-Evolving}: A Self-Evolving OCSR System\\ without Human Annotation}
\author{Xi Fang\qquad Chaozheng Huang}
\newcommand{\emails}{\texttt{\{fangxi, huangchaozheng\}@dp.tech}}
\newcommand{\team}{Uni-Parser Team}
\newcommand{\company}{DP Technology}
\date{December 10, 2026}
\definecolor{linkblue}{HTML}{184F83}
\hypersetup{pdftitle={MolParser-2-Evolving: A Self-Evolving OCSR System without Human Annotation},pdfauthor={Xi Fang, Chaozheng Huang},colorlinks=true,linkcolor=linkblue,citecolor=linkblue,urlcolor=navy,bookmarksnumbered=true}
\AtBeginDocument{\newgeometry{textwidth=6.65in,textheight=9.35in,top=.82in,footskip=28pt}}
\DeclareMathSizes{6.47496}{6}{5}{5}
\DeclareMathSizes{9.5}{9}{7}{5}
\DeclareMathSizes{11}{10.95}{8}{6}
\let\originalnormal\normalsize
\renewcommand{\normalsize}{\originalnormal\fontsize{11}{13.1}\selectfont}
\AtBeginDocument{\normalsize\setlength{\parindent}{1.5em}}
\makeatletter
\definecolor{authorink}{HTML}{182230}
\definecolor{affiliationink}{HTML}{374151}
\definecolor{metaink}{HTML}{596579}
\renewcommand{\maketitle}{%
  \thispagestyle{empty}%
  \noindent\raisebox{-6pt}{\includegraphics[height=24pt]{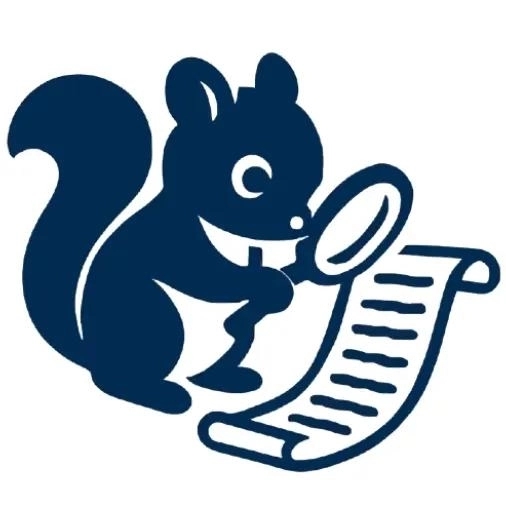}}%
  \hspace{4pt}{\Large\brand}\hfill
  {\small\textcolor{navy}{\scshape Technical Report}%
   \enspace\textcolor{metaink}{\textperiodcentered\enspace\@date}}\par
  \vspace{5pt}{\color{navy}\hrule height .8pt}\vspace{26pt}
  \begingroup
    \centering
    {\fontsize{18}{22}\selectfont\bfseries\@title\par}
    \vspace{16pt}
    {\fontsize{12.5}{15}\selectfont\bfseries\color{authorink}\@author\par}
    \vspace{5pt}
    {\fontsize{10.5}{13}\selectfont\color{affiliationink}%
     \team\enspace\textperiodcentered\enspace\company\par}
    \vspace{3pt}
    {\fontsize{9.5}{12}\selectfont\color{metaink}\emails\par}
    \vspace{9pt}
    {\fontsize{10.5}{13}\selectfont
     \href{\demo}{\textcolor{linkblue}{\texttt{\demo}}}\par}
  \endgroup
  \vspace{21pt}}
\renewenvironment{abstract}{%
  \par{\centering\fontsize{12}{15}\selectfont\bfseries Abstract\par}
  \vspace{8pt}
  \leftskip=24pt\rightskip=24pt
  \fontsize{10}{12.6}\selectfont
  \setlength{\parindent}{1.5em}%
  \setlength{\parskip}{2pt}%
  \noindent\ignorespaces
}{\par\vspace{14pt}}
\long\def\@makecaption#1#2{\vskip 5pt\begingroup\fontsize{10}{11.8}\selectfont
\setbox\@tempboxa\hbox{\textbf{#1.} #2}\ifdim\wd\@tempboxa>\linewidth
\noindent\textbf{#1.} #2\par\else\centerline{\box\@tempboxa}\fi\endgroup\vskip 5pt}
\makeatother
\definecolor{gainink}{HTML}{087344}
\definecolor{lossink}{HTML}{B52A32}
\newcommand{\reporttable}{\fontsize{9.5}{11.3}\selectfont\setlength{\tabcolsep}{3pt}\renewcommand{\arraystretch}{1.16}}
\newcommand{\gain}[1]{{\footnotesize\textcolor{gainink}{(+#1)}}}

\newcommand{\noteunder}[1]{\par\vspace{3pt}\noindent\begin{minipage}{\linewidth}\raggedright\fontsize{9}{10.7}\selectfont #1\end{minipage}\par}
\newcommand{\barsub}[1]{\par\noindent{\setlength{\fboxsep}{0pt}\colorbox[HTML]{E4E8EB}{\makebox[\linewidth]{\rule[-4pt]{0pt}{15pt}\fontsize{10}{12}\selectfont\bfseries #1}}}\par\nointerlineskip}
\newcommand{\coltitle}[3]{{\setlength{\fboxsep}{0pt}\colorbox[HTML]{#1}{\makebox[#2]{\rule[-4pt]{0pt}{15pt}\fontsize{9.5}{11}\selectfont #3}}}}
\newcommand{\chemcode}[1]{{\fontsize{9.3}{11.3}\selectfont\ttfamily #1}}

\newcommand{\esmark}[1]{\textcolor[HTML]{B42331}{#1}}
\begin{document}
\raggedbottom
\maketitle
\begin{abstract}
The growing use of AI agents in scientific literature analysis increases the need for optical chemical structure recognition (OCSR) that reliably converts molecular diagrams into machine-readable representations. MolParser has enabled large-scale, low-cost, and accurate end-to-end recognition of chemical structures in real-world literature, while E-SMILES has broadened the range of representable molecules and Markush structures. Nevertheless, substantial challenges remain at the boundaries of both representation and recognition. Complex stereochemical configurations often require interpretation beyond local atom--bond extraction, and intricate Markush structures can exceed the expressive capacity of existing representations. These cases also make training data increasingly difficult to annotate because conventional chemical drawing tools impose representational constraints, and tracing a source diagram does not necessarily recover its intended stereochemistry.
We present \textbf{MolParser-2-Evolving} (abbreviated as \textit{MolParser-2-Evo}), a self-evolving OCSR system that jointly advances molecular representation, training data, and recognition without additional human annotation. The system uses large-scale inference over scientific literature to identify challenging cases, guiding the evolution of E-SMILES and the iterative refinement of training data and models. This coupled process expands the space of encodable structures while improving recognition within it. MolParser-2-Evo aims to reduce reliance on manual annotation and drawing-tool development while advancing OCSR for complex stereochemical and Markush structures. API usage is documented on \href{https://github.com/dptech-corp/MolParser\#commercial-api}{GitHub}.
\end{abstract}

\begin{figure}[ht]
\centering
\includegraphics[width=0.95\linewidth]{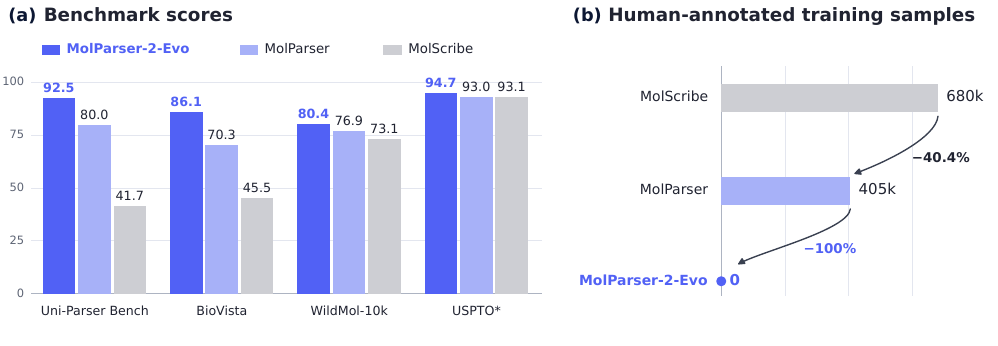}
\caption{OCSR accuracy and manual annotation counts. (a) Accuracy across four benchmarks. (b) Number of manually labeled training samples. Across pretraining and self-evolution, \model{} requires no direct per-sample human annotation.}
\label{fig:overview}
\end{figure}

\vfill{\color{navy}\hrule}\clearpage

\clearpage
\section{Introduction}

\subsection{Optical chemical structure recognition}

Molecular structure diagrams in scientific literature and patents encode a wealth of chemical information that cannot be fully substituted by body text, including atom connectivity, stereochemistry, substitution patterns, and generalized structure definitions. As large language models and scientific agents increasingly participate in literature retrieval, reaction analysis, and chemical knowledge integration, converting such visual information into accurate and computable structural representations has become an important foundation for connecting scientific literature with automated research workflows. Optical Chemical Structure Recognition (OCSR)~\cite{filippov2009optical} undertakes this conversion task. However, drawing conventions, structural representations, and image quality in real-world literature are highly diverse, requiring systems not only to recognize visible atoms and bonds but also to faithfully recover the chemical semantics expressed in the diagrams.

Existing OCSR methods largely follow two approaches: explicit molecular graph reconstruction and end-to-end sequence generation. Graph-based methods such as ChemGrapher~\cite{oldenhof2020chemgrapher}, MolScribe~\cite{qian2023molscribe}, and MolGrapher~\cite{morin2023molgrapher} identify atoms and bonds in the image and infer how they connect. They assemble these predictions into a molecular graph, often using chemical constraints to guide reconstruction. This approach links individual predictions to their locations in the drawing, making the resulting structure easier to inspect. Some systems also infer chirality and expand chemical abbreviations. Errors in detection, connectivity assignment, or post-processing can propagate to the final structure. Even when the local connectivity is correct, interpreting a complex diagram may require drawing conventions that apply to the structure as a whole.

Sequence-based OCSR methods, including DECIMER~\cite{rajan2023decimer}, SwinOCSR~\cite{xu2022swinocsr}, and MolParser~\cite{fang2025molparser}, map molecular images directly to linear chemical representations, reducing reliance on explicit geometric assembly. In our earlier work on MolParser, we introduced Extended-SMILES (E-SMILES) to represent abbreviations and Markush structures found in scientific literature. Its compact text format facilitates integration with language models, structure search tools, and agent workflows. Recognition accuracy depends both on whether the target notation can express the depicted structure and on whether the model can recover its topology and stereochemistry. MolParser improved recognition on real-world diagrams by combining large-scale synthetic training data with examples selected from the literature through active learning, using agreement among multiple models' predictions as a measure of confidence.

Subsequent work extended this approach to document-level processing. Uni-Parser~\cite{fang2025uni} integrated OCSR into a multimodal document parsing system, enabling molecular diagrams to be extracted at scale and linked to their surrounding text. MolParser 1.5~\cite{fang2025uni} used agreement among multiple recognizers to expand its training set of real-world diagrams, while MolParser-Mobile~\cite{fang2026molparser} combined a lightweight architecture with large-scale training on real images to reduce inference cost. At this scale, even uncommon drawing conventions recur. Some expose gaps in training coverage, while others reveal structures that the current notation cannot fully express. The challenge is to distinguish these cases and use them to improve both recognition and representation.

\subsection{Representation gap and recognition gap in OCSR}

We divide this problem into two interrelated aspects: the \emph{representation gap} and the \emph{recognition gap}. A representation gap occurs when existing encoding specifications and supporting tools cannot fully preserve the chemical information in a source image, even when the diagram is understood correctly by a human expert. Real-literature features---including uncertain attachment sites, nested substructures, structural repeating units (SRUs), abstract connections, complex stereochemical depictions, and metal coordination---require semantic support beyond standard connectivity; without a faithful, canonical target representation, such samples cannot provide effective training supervision. A recognition gap occurs when a structure is already encodable, yet the model fails to reliably recover its connectivity, stereochemistry, or substitution semantics. Complex stereochemistry highlights this disconnect between local visual cues and holistic chemical interpretation, as detecting wedges, dashes, or atom labels often must be combined with the overall structure, drawing conventions, and surrounding annotations. For instance, if the output language supports uncertain ring attachment but the model selects a specific carbon, the error can be corrected under the existing specification; however, if the figure allows attachment across several rings while the language permits only one, a faithful target requires extending the language, since training on arbitrarily chosen sites merely reinforces the error. Expanding OCSR coverage therefore requires first expressing these chemical semantics faithfully and then recognizing and generating them reliably, while preserving uncertainty whenever source evidence cannot uniquely determine a structure.

These challenges also limit manual annotation. Labeling complex structures requires simultaneous image interpretation, chemical judgment, and target encoding. Coverage is further bounded by the structure classes supported by the annotation tool. For example, tracing 2D drawings of glucose, chair conformations, or bridged rings captures only visual geometry rather than true stereochemical configurations or generalized constraints. This gap explains why end-to-end methods outperform atom-bond approaches, yet it also makes manual annotation much harder.

\subsection{Self-evolution in OCSR}

To address these challenges, we introduce \textbf{MolParser-2-Evolving} (\textit{MolParser-2-Evo}), an inference-driven OCSR self-evolution framework that requires no per-sample human annotation during operation. As illustrated in Figure~\ref{fig:overview}, it achieves state-of-the-art accuracy across multiple benchmarks, reaching $92.5$ on our in-house Uni-Parser Bench (vs.\ $80.0$ for MolParser) and $86.1$ on the BioVista OCSR Bench (vs.\ $70.3$ for MolParser). During inference, two heterogeneous models differing in architecture, training data, and methodology independently generate E-SMILES predictions. Predictions with complete semantic equivalence pass validity checks to serve users and are screened for visual and structural novelty as pseudo-label candidates. Disagreements and failed checks route to automated auditing.

Automated verification is performed by the \textbf{MolParser OCSR Auditor}, a staged MLLM agent workflow that inspects source diagrams to correct encodable recognition errors, filter invalid inputs, defer underdetermined cases, and isolate representation gaps (Section~\ref{sec:loop}). Validated outcomes drive three coupled evolutionary loops: (i)~\emph{representation evolution}, where the Representation Extension Agent expands E-SMILES and its supporting toolchain to re-encode previously unrepresentable structures; (ii)~\emph{data and model evolution}, which curates versioned pseudo-labels, audited corrections, and re-encoded samples for iterative recognizer updates while preserving two-model heterogeneity; and (iii)~\emph{auditing evolution}, which distills multi-stage review logs into regression-tested Auditor skills without modifying MLLM weights.

\section{From SMILES to E-SMILES~2.0}
\label{sec:repr}

\begin{figure}[t]
\centering
\newcommand{\tile}[4][55]{\begin{minipage}[t]{.325\linewidth}\centering
\begin{minipage}[c][61pt][c]{\linewidth}\centering\includegraphics[width=.93\linewidth,height=#1pt,keepaspectratio]{figures/vector/#2.pdf}\end{minipage}\par
{\fontsize{9.4}{10.6}\selectfont\bfseries #3\par}{\fontsize{8.3}{9.8}\selectfont\ttfamily\color{navy}#4\par}\end{minipage}}
\newcommand{\band}[1]{\par\vspace{3pt}\noindent{\setlength{\fboxsep}{0pt}\colorbox[HTML]{E9EFF4}{\makebox[\linewidth]{\rule[-3pt]{0pt}{13pt}\fontsize{9.5}{11}\selectfont\color{navy}\bfseries #1}}}\par\nointerlineskip}
\begingroup\setlength{\parskip}{0pt}
\band{Molecular graphs and attachment points}
\tile{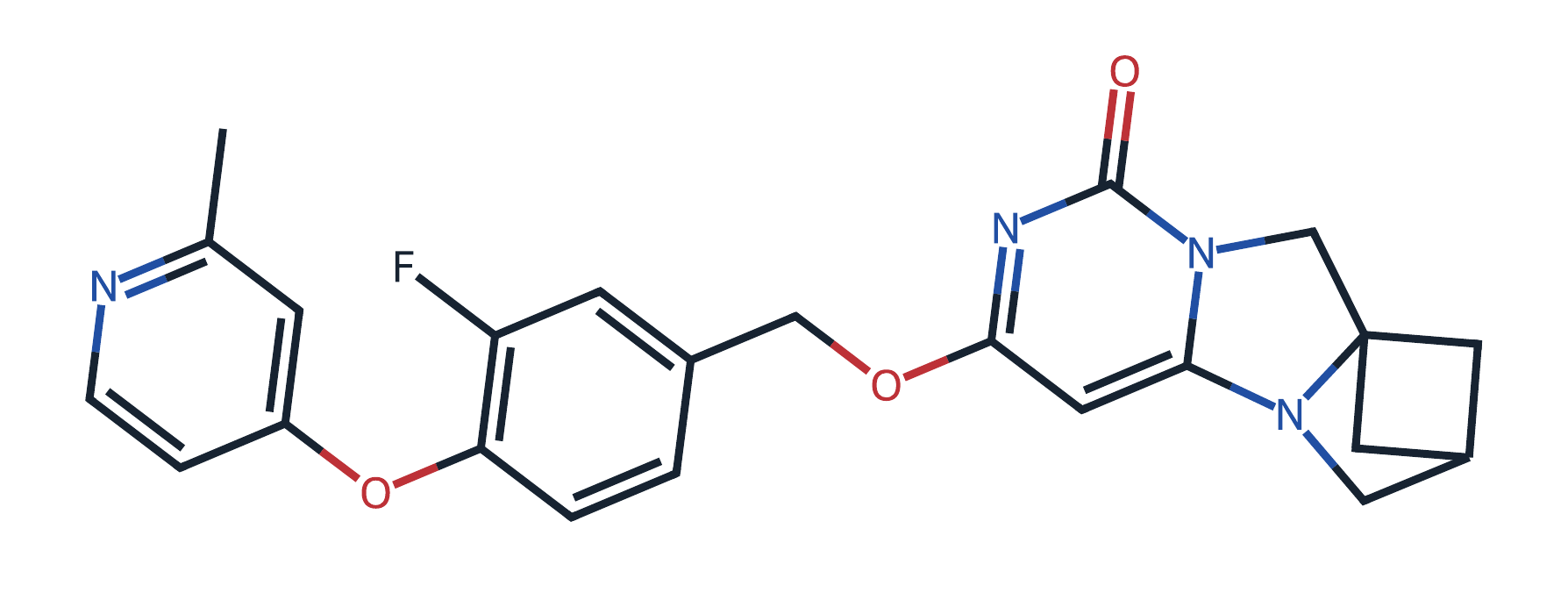}{(a) Ordinary molecule}{<sep>}\hfill
\tile[40]{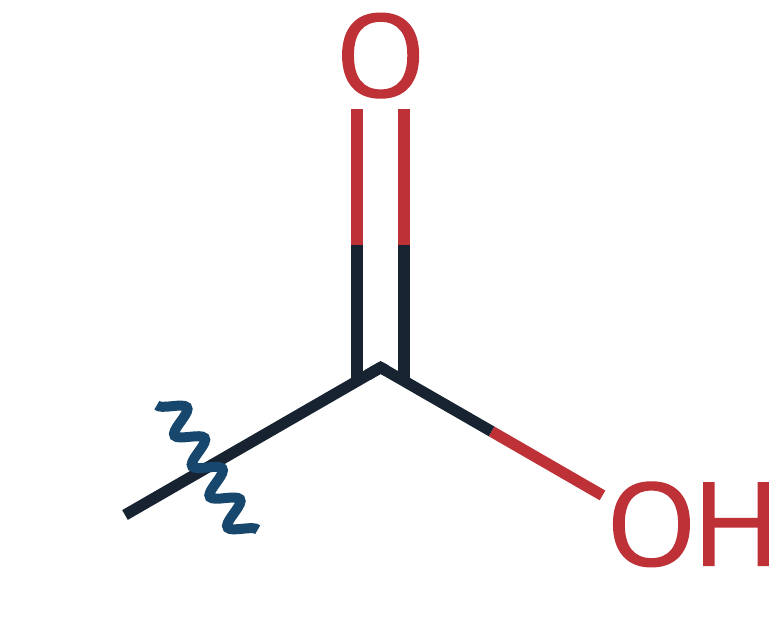}{(b) Open attachment point}{<d>0:<dum></d>}\hfill
\tile{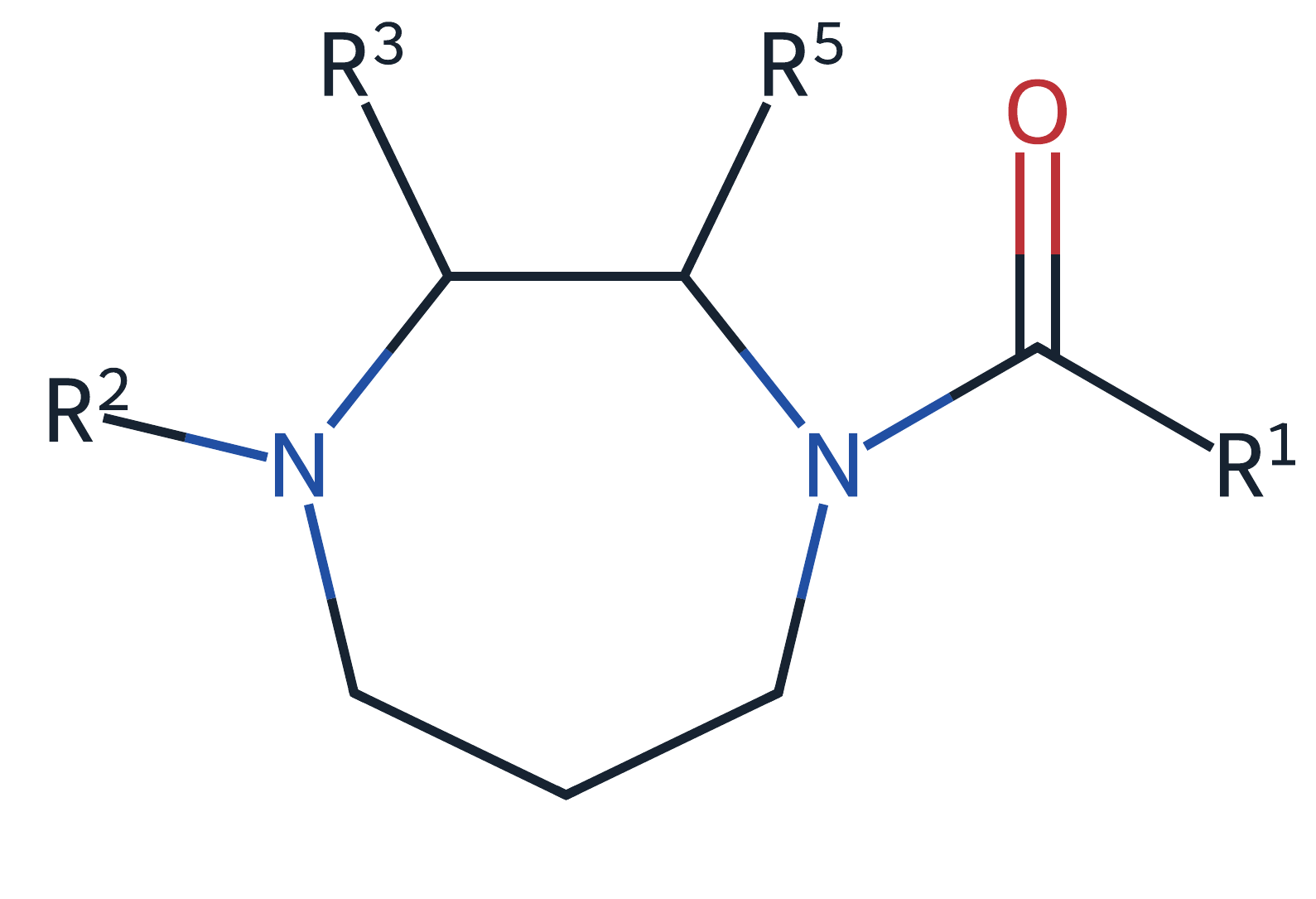}{(c) Markush group}{<a>8:R[2]</a>}
\band{Ring attachments and abstract rings}
\tile[43]{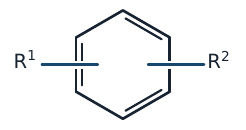}{(d) Unspecified site}{<r>0:R[1]</r>}\hfill
\tile{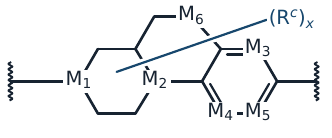}{(e) Multi-ring region}{<r>0,1:R[c]?x</r>}\hfill
\tile{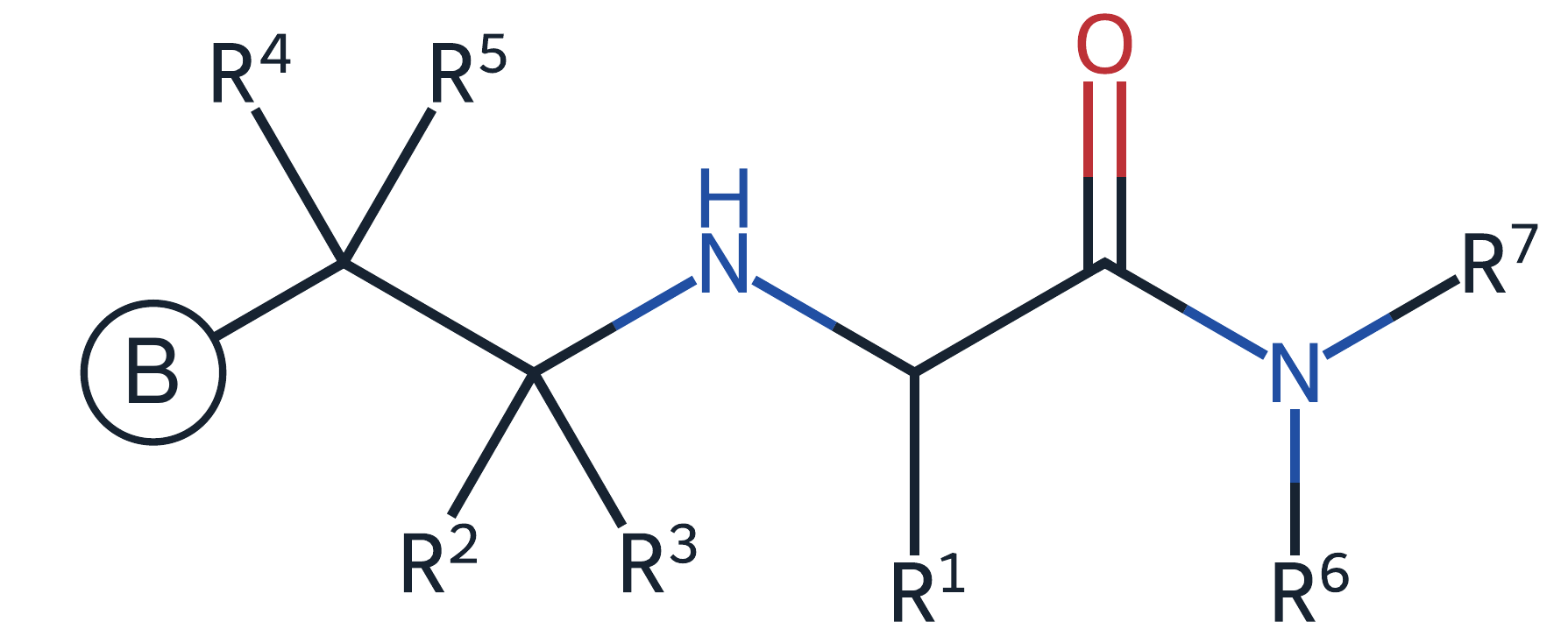}{(f) Abstract ring}{<c>9:B</c>}
\band{Scope of repetition}
\tile[58]{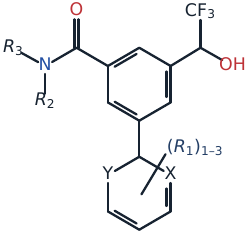}{(g) Substituent count}{<r>1:R[1]?1-3</r>}\hfill
\tile{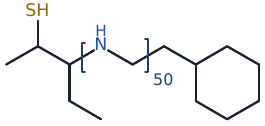}{(h) Local repeat}{<g>[3:2]:[4:5]:|Sg:50|</g>}\hfill
\tile{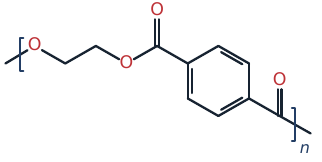}{(i) Polymer repeat unit}{\fontsize{7.8}{9.5}\selectfont <d>0:<dum></d><d>12:<dum></d>|Sg:n|}
\band{Symbols, virtual connections, and stereochemistry}
\tile{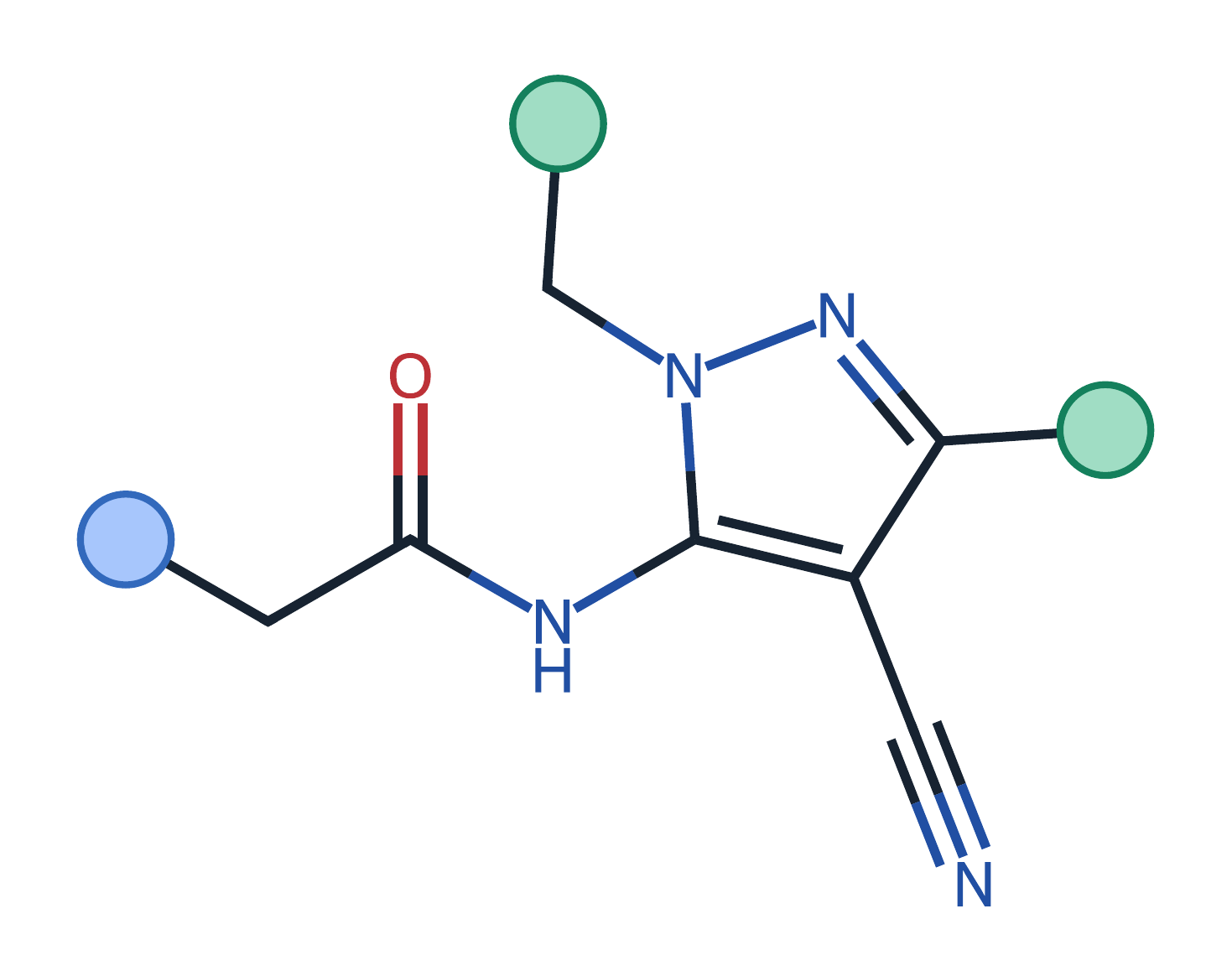}{(j) Special Markush group}{<a>0:<id>[blue]</a>}\hfill
\tile{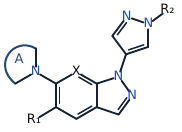}{(k) Virtual arc}{<v>0:A:[4:5]</v>}\hfill
\tile{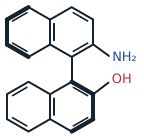}{(l) Stereogenic axis}{<x>[10:11]:Sa</x>}
\par\vspace{4pt}{\color{navy}\hrule height .55pt}\endgroup
\caption{E-SMILES 2.0 examples. Each panel highlights the relevant syntax. Appendix~\ref{app:source} pairs the source images with complete sequences.}
\label{fig:examples}
\end{figure}

SMILES encodes atoms and bonds in traversal order, using parentheses for branches and paired digits for ring closures~\cite{weininger1988smiles}. In scientific literature, however, chemical diagrams often depict abbreviations, open attachment points, repeating units, or molecule families known as Markush structures that standard SMILES cannot faithfully encode. MolParser introduced E-SMILES to preserve these semantics in a linear sequence of the form \texttt{BASE<sep>EXTENSION}~\cite{fang2025molparser}. The \texttt{BASE} component is an RDKit-compatible SMILES string that admits wildcard atoms (\texttt{*}) as indexed placeholders. Even a fully specified molecule retains the separator, as in \texttt{CCO<sep>} for ethanol. Building on this format, E-SMILES~2.0 expands the tag vocabulary to cover multi-ring attachments, abstract rings, scoped repetitions, symbolic Markush groups, virtual arcs, and axial stereochemistry (Figure~\ref{fig:examples}).

\paragraph{Basic E-SMILES representation.}
In \texttt{C=C*<sep><a>2:Me</a>}, the two carbons occupy zero-based indices 0 and 1, while the wildcard \texttt{*} occupies index 2. The extension tag assigns the abbreviation \texttt{Me} to placeholder 2. Replacing \texttt{Me} with \texttt{R} leaves a variable substituent at the same site. Similarly, in Figure~\ref{fig:examples}c, the superscript in $R^2$ names the Markush group (encoded as \texttt{R[2]}), while index 8 locates its attachment site on the scaffold.

\paragraph{What changed in E-SMILES~2.0.}
Original E-SMILES distinguished named groups (Figure~\ref{fig:examples}c), unspecified single-ring sites (d), and abstract rings (f). E-SMILES~2.0 separates open attachment points (b) and extends site uncertainty to multi-ring regions (e). It also distinguishes three repetition scopes: substituent counts (g), bond-bounded local fragments (h), and polymer repeat units between two open attachment points (i). New tags also preserve symbolic endpoints (j), virtual arcs (k), and axial chirality (l). Beyond these examples, Appendix~\ref{app:source} details the full E-SMILES~2.0 syntax and additional constructs.

\section{Inference-Driven Self-Evolution}
\label{sec:loop}

\begin{figure}[t]
\centering
\includegraphics[width=\linewidth,trim=0 0 0 67,clip]{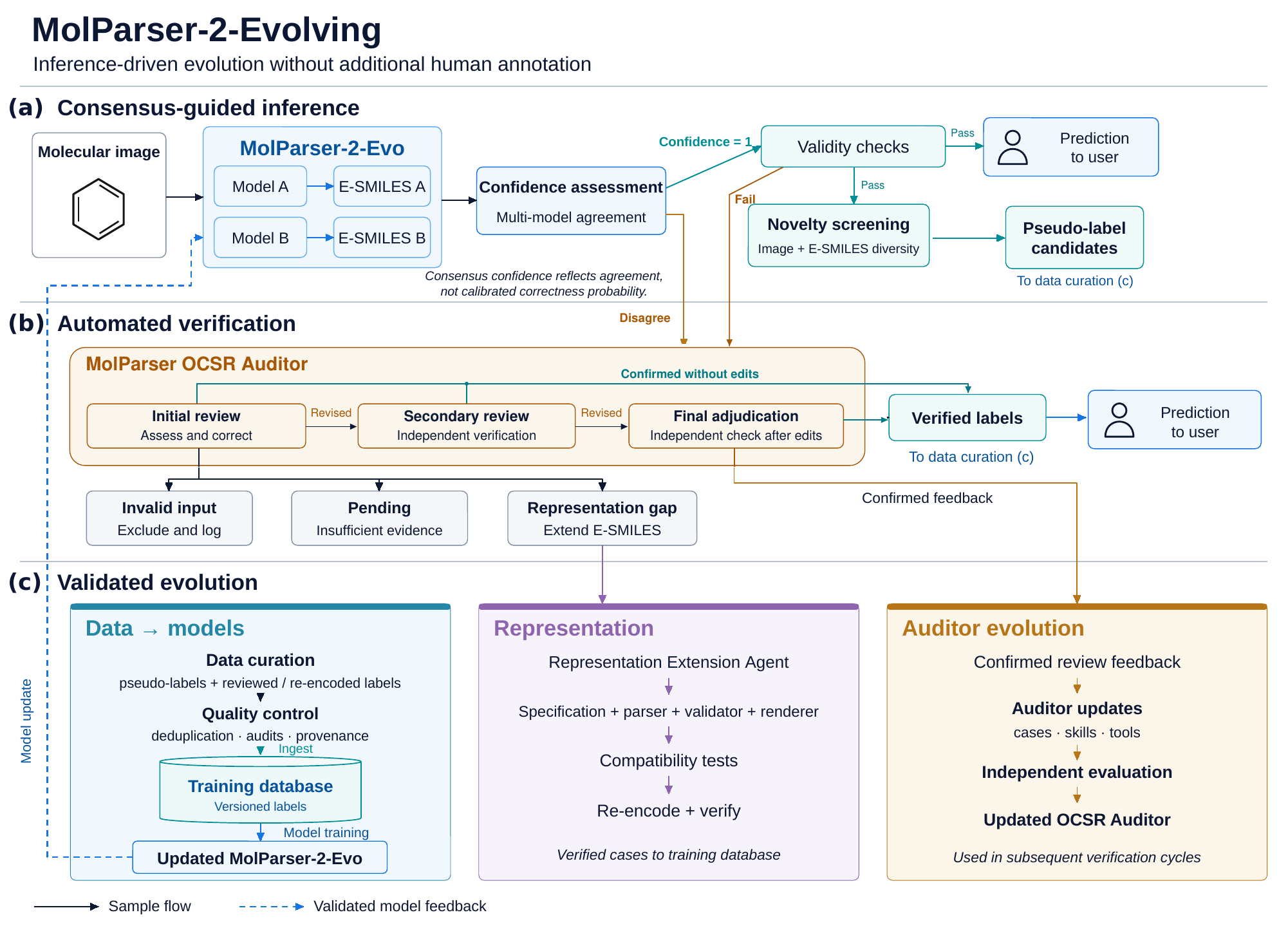}
\caption{Overview of the inference and self-evolution loop. (a) Two recognizers independently predict E-SMILES strings for the same input image. (b) Any disagreement or validity failure triggers an audit against the source image. (c) Verified examples update the recognizers, recurring representation gaps drive E-SMILES extensions, and audit histories refine the Auditor.}
\label{fig:loop}
\end{figure}

Figure~\ref{fig:loop} outlines the closed-loop architecture of \model{}. During live inference, incoming molecular diagrams first pass through dual-recognizer consensus and validity checks (Figure~\ref{fig:loop}a), routing disagreements or invalid strings to the MolParser OCSR Auditor for image-grounded diagnosis and correction (Figure~\ref{fig:loop}b). Validated outcomes then feed three decoupled update pipelines---recognizer retraining on curated labels, E-SMILES representation extensions, and regression-tested Auditor skill updates---each evaluated independently before deployment into subsequent inference cycles (Figure~\ref{fig:loop}c).

\subsection{Consensus-guided inference}

For each incoming molecular image $I$, two heterogeneous \model{} recognizers independently generate E-SMILES candidates, $y_A$ and $y_B$. These models differ in architecture, training data composition, and training protocol to diversify their error patterns. We define their agreement as
\[
A(I)=\mathbf{1}\!\left\{y_A\equiv_{\mathrm{chem}}y_B\right\}.
\]
This equivalence check compares atom identities, connectivity, bond orders, formal charges, stereochemistry, and E-SMILES extension records, including abbreviations, Markush labels, and repeating units. Two strings with different atom traversal orders still agree if their molecular graphs align and their extension records map to the same chemical entities. Conversely, two candidates sharing the same base graph will disagree if their repeat boundaries enclose different atoms.

Complete agreement yields a consensus confidence of $1.0$, whereas any discrepancy falls below this threshold. The system uses this score solely for routing rather than as a calibrated probability of correctness, because both recognizers can still make the same error.

Let $V(I)$ denote whether a candidate passes all syntax, extension index, and structural validity checks. When $A(I)=1$ and $V(I)=1$, the system returns the prediction directly. Any disagreement or validity failure routes the sample to the Auditor, even when both recognizers produce the same invalid output.

Adding a sample to the training set requires two further checks. First, the novelty screen $N(I)$ evaluates incremental value---whether the image expands visual or structural coverage. Visual coverage spans drawing styles, fonts, layouts, resolutions, scan noise, and cropping. Structural coverage spans molecular scaffolds, substitution patterns, stereochemistry, abbreviations, Markush labels, and repeating units. For instance, a degraded scan of a familiar scaffold adds visual diversity, whereas a standard drawing of a rare stereochemical configuration adds structural diversity. Second, the quality screen $Q(I)$ performs deduplication, quality filtering, and additional auditing where applicable. Consequently, an agreement-based pseudo-label enters training only when
\[
A(I)=V(I)=N(I)=Q(I)=1.
\]
A reliable prediction can therefore be returned to the user even if the training database already covers similar examples. In addition, the system periodically spot-checks consensus outputs to catch errors shared by both recognizers.

\subsection{Image-based diagnosis and verification}

When $A(I)=0$ or $V(I)=0$, the \textbf{MolParser OCSR Auditor} inspects the source image alongside both predictions and their differences. These differences help pinpoint likely errors, such as a missing atom, a misread abbreviation, an incorrect stereochemical assignment, or a misplaced repeat boundary. Because both models can overlook the same feature, the Auditor also examines the entire diagram. It unifies visual inspection, error localization, E-SMILES correction, and verification into a single workflow.

The Auditor evaluates three initial conditions: whether the candidate E-SMILES strings are syntactically and chemically valid, whether comparing the source image against the rendered candidates provides sufficient visual evidence, and whether current E-SMILES syntax can faithfully encode the structure. Table~\ref{tab:routing} summarizes the four resulting outcomes.

\begin{table}[!ht]
\centering
\caption{Audit outcomes for an incoming molecular image.}
\label{tab:routing}
\reporttable
\begin{tabular*}{\linewidth}{@{\extracolsep{\fill}}
  >{\raggedright\arraybackslash}p{.22\linewidth}
  >{\raggedright\arraybackslash}p{.36\linewidth}
  >{\raggedright\arraybackslash}p{.36\linewidth}@{}}
\toprule
\textbf{Outcome} & \textbf{Decision criterion} & \textbf{Action}\\
\midrule
Determinable and encodable &
The drawing supports a clear interpretation that current E-SMILES can express. &
Confirm or revise the candidate and submit it for independent verification.\\
Representation gap &
The chemical relation is clear, but current E-SMILES loses part of its meaning. &
Forward the image, attempted encoding, and missing relation to the Representation Extension Agent.\\
Pending &
Visual evidence is insufficient, or review leaves a material issue unresolved. &
Retain the sample and log the missing evidence or unresolved decision.\\
Invalid input &
The image is non-molecular, a critical region is unusable, or the drawing contains a clear contradiction. &
Exclude the sample from training and archive the image with the exclusion reason.\\
\bottomrule
\end{tabular*}
\end{table}

For a determinable and encodable structure, the Auditor executes a three-stage verification workflow on the source image and the candidate E-SMILES predictions. Each stage uses a dedicated review agent, with later stages using a higher reasoning budget or a stronger base model. Automated parsing, constraint checks, and re-rendering assist all three agents throughout the process. The workflow follows a gated escalation rule. Whenever an agent confirms that the current candidate requires no edits, the candidate is returned to the user and admitted to the training set. If modifications are needed, the agent revises the candidate and escalates it to the next stage.

During the \emph{initial review}, the first agent evaluates the initial candidate predictions against the source image and applies minimal corrections while preserving matching segments. If an edit alters the scaffold or atom order, the agent updates dependent extension indices and rechecks connectivity, stereochemistry, attachment sites, and repeat boundaries. Details lacking visual evidence are logged as unresolved.

During the \emph{secondary review}, a stronger agent independently examines the full diagram to verify the revised candidate. It specifically checks for downstream side effects of the initial edit, such as altered stereochemical order or shifted attachment references. If further revisions are needed, the system logs the prior candidate and edit rationale before escalating.

During \emph{final adjudication}, the strongest agent evaluates the latest candidate against the source image, focusing on disputed relations and prior edits. Any edit at this stage requires an additional independent check. Unresolved cases remain pending, are excluded, or route to representation extension based on the available evidence. Ultimately, acceptance rests on faithfully preserving the chemical information in the source diagram.

\subsection{From verified cases to system updates}

\paragraph{MolParser model updates.}
The training database admits examples from three sources: screened agreement predictions, independently verified corrections, and verified re-encodings generated after a representation extension. Specifically, agreement predictions undergo visual and scaffold deduplication to form a coreset. Each record stores the source image, initial predictions, final target, and audit evidence. It also logs the exact versions of the recognizers, Auditor skills, and E-SMILES specification. Source tags enable separate reliability tracking and support sampling or weighting by label origin. A model update is triggered when newly admitted examples reach a preset volume threshold.

\paragraph{E-SMILES representation updates.}
When a representation gap arises, the Auditor logs the visual evidence, the attempted encodings, and the specific chemical information lost. The Representation Extension Agent clusters recurring cases and determines whether they require a new syntax rule or a repair to an existing tool. Each proposed extension defines the chemical semantics and syntax of the new record while updating the parser, validator, and renderer in tandem. Before release, the update is checked against valid examples, invalid examples, and legacy encodings from earlier versions. Once compatible tools are deployed, the Auditor re-encodes the accumulated cases and verifies each result against its original drawing prior to training admission.

\paragraph{Auditor skills updates.}
The audit history records every candidate, edit, verdict, and supporting observation. Repeated omissions or revisions pinpoint where a review procedure needs to change. For example, displaced abbreviations can motivate an endpoint check after expansion, while stereochemical errors can trigger a neighbor-order check after graph edits. Recurring index errors can also be addressed directly inside the validator. Confirmed cases are grouped by error pattern to formulate candidate Auditor skills. A skill may include retrievable examples, visual inspection guidance, verification rules, or tool-usage instructions, along with its supporting evidence and applicability conditions. Before release, each skill is evaluated on both its motivating cases and regression benchmarks to guard against unnecessary edits, incorrect exclusions, and excessive review cost. In this way, the system updates the Auditor's procedures without changing its underlying model weights.

These three components evolve on decoupled schedules. A verified review rule takes effect in the next audit, whereas a recognizer update requires retraining and evaluation. Similarly, a representation change activates once its supporting tools agree on the new semantics. Independent versioning keeps regressions traceable. For example, if a previously accepted label fails after a parser update, the system can evaluate that stored label under both parser versions before initiating any model retraining.

\section{Experiments}
\label{sec:exp}

\subsection{Experimental setup}

\paragraph{Recognition architecture and pretraining.}
\model{} shares the same 216M-parameter encoder-decoder architecture as MolParser~\cite{fang2025molparser} and MolParser~1.5~\cite{fang2025uni}, pairing a Swin Transformer encoder~\cite{liu2021swin} with a BART decoder~\cite{lewis2020bart}. These models differ only in their training data. Following MolParser, the training process is split into two stages: large-scale pretraining and supervised fine-tuning (SFT). In our framework, self-evolution occurs exclusively during the SFT stage. Pretraining is computationally expensive because the model must learn visual molecular inputs and E-SMILES generation from scratch. Restricting self-evolution to SFT substantially reduces training overhead, accelerating model updates from days to hours.

For \model{}, we substantially scale up the pretraining corpus. The synthetic portion combines more than 110M molecular drawings covering both standard molecules and Markush structures. Molecular scaffolds are drawn from the ZINC-20 dataset~\cite{irwin2020zinc20} and diversified using E/Z isomerization, chiral substitution, functional group replacement, and fragment splicing. We also incorporate structural repeating unit (SRU) and Markush examples from MolParser-7M~\cite{fang2025molparser}. These synthetic structures are filtered only for valid chemical valence and successful rendering, without requiring real-world chemical stability.

In addition, we incorporate pseudo-labeled real-world diagrams sampled from MolGallery-10M~\cite{fang2026molparser}, a literature dataset originally compiled for MolParser-Mobile. Several internal recognizers, including MolParser~1.5, evaluate these diagrams for cross-model consistency filtering. We then apply strict visual and scaffold deduplication to remove near-duplicates. Next, we subsample the remaining images by scaffold and E-SMILES category to limit repeated supervision from common structures. This pipeline yields a compact coreset of 2M pseudo-labeled images. Notably, the pretraining stage uses no direct human-annotated data, relying solely on synthetic structures and cross-model pseudo-labels.

Scaling the synthetic corpus and enforcing stricter quality filtering on real literature cutouts substantially improve generalization over the original MolParser. On our in-house Uni-Parser Bench, \model{} reaches 85.8\% OCSR accuracy after pretraining alone. By comparison, the first-generation MolParser achieved 80.0\% only after completing both pretraining and fine-tuning. These gains confirm that scaling synthetic drawings and filtered pseudo-labels builds a strong foundation for subsequent self-evolution during SFT. Pretraining (1 epoch only) completes in 5 days on eight RTX-4090D GPUs.

\paragraph{MolParser OCSR Auditor configuration.}
Table~\ref{tab:auditor_stages} lists the base MLLM and reasoning budget assigned to each verification stage; later passes allocate greater test-time compute or a stronger frontier model under the same image-grounded acceptance criteria.

\begin{table}[!ht]
\centering
\caption{Agent configurations and outputs for three-stage verification.}
\label{tab:auditor_stages}
\reporttable
\begin{tabular*}{\linewidth}{@{\extracolsep{\fill}}
  >{\raggedright\arraybackslash}p{.16\linewidth}
  >{\raggedright\arraybackslash}p{.24\linewidth}
  >{\raggedright\arraybackslash}p{.27\linewidth}
  >{\raggedright\arraybackslash}p{.26\linewidth}@{}}
\toprule
\textbf{Stage} & \textbf{Model and reasoning budget} & \textbf{Primary check} & \textbf{Recorded output}\\
\midrule
Initial review &
GPT-6.1~Sol, medium &
Judge candidate correctness against the image and propose initial edits if needed. &
Candidate, disposition, edit log, and supporting evidence.\\
Secondary review &
GPT-6.1~Sol, high &
Independently review initial edits for correctness, errors, or downstream risks. &
Independent verdict, revised candidate, or unresolved issues.\\
Final adjudication &
GPT-6~Astra, high &
Recheck prior edits against the image and determine the final corrected result. &
Verified label or other disposition, with the audit rationale.\\
\bottomrule
\end{tabular*}
\end{table}

\paragraph{Data admission and model training.}
We start from the pretrained \model{} checkpoint and run self-evolution on an internally collected dataset for one week. Table~\ref{tab:admission} summarizes the evidence required for each source of new supervision. We accumulate accepted examples across cycles and mix them with representative historical samples during training. This replay strategy preserves coverage of previously learned structures and drawing styles. Of the two OCSR recognizers, one is the primary \model{} model that undergoes updates, while the other serves as an auxiliary recognizer. To preserve diversity across cycles, the two models maintain distinct architectures, data versions, sampling seeds, and training parameter settings.

\begin{table}[!ht]
\centering
\caption{Sources of supervision admitted during self-evolution.}
\label{tab:admission}
\reporttable
\begin{tabular*}{\linewidth}{@{\extracolsep{\fill}}
  >{\raggedright\arraybackslash}p{.20\linewidth}
  >{\raggedright\arraybackslash}p{.31\linewidth}
  >{\raggedright\arraybackslash}p{.42\linewidth}@{}}
\toprule
\textbf{Label source} & \textbf{Example} & \textbf{Admission evidence}\\
\midrule
Agreement prediction &
A known scaffold in an underrepresented scan style. &
Equivalent predictions, valid structural references, additional coverage, and successful quality and duplicate checks.\\
Audited correction &
An initial prediction assigns the wrong boundaries to a repeating unit. &
Visual evidence for the boundaries, a recorded revision history, and independent confirmation of the final candidate.\\
Verified re-encoding &
The drawing allows a substituent to attach across two rings. &
A compatible representation and tool release, followed by verification of the new encoding against the original image.\\
\bottomrule
\end{tabular*}
\end{table}

\paragraph{Benchmarks and reporting.}
We report recognition accuracy (\%) on Uni-Parser Bench~\cite{fang2025uni}, BioVista~\cite{yan2025biominer}, WildMol-10k~\cite{fang2025molparser}, and USPTO*~\cite{filippov2009optical}. For USPTO*, we retain 5,704 images after excluding cases that RDKit cannot load or evaluate. Across all training runs, we use fixed hyper-parameters without tuning on any evaluation benchmark. In Tables~\ref{tab:progress},~\ref{tab:main} and~\ref{tab:mobile_evo}, bold marks the highest score in each column, and underlining marks the second highest.

\subsection{Progress over one week}

Table~\ref{tab:progress} uses the pretrained \model{} checkpoint as its baseline. This choice measures how much the scores changed during the observed week. A comparison with the original MolParser also includes differences acquired during pretraining.

\begin{table}[!ht]
\centering
\caption{Recognition accuracy of \model{} by cumulative number of examples accepted during evolution. Parentheses give percentage-point gains over the pretrained checkpoint.}
\label{tab:progress}
\reporttable
\def\change#1{\makebox[2.65em][r]{#1}}
\begin{minipage}{.82\linewidth}
\begin{tabular*}{\linewidth}{@{\extracolsep{\fill}}lcc@{}}
\toprule
\textbf{Cumulative examples} &
\textbf{Uni-Parser Bench} &
\textbf{BioVista}\\
\midrule
0 (pretrained) &
85.8\change{} &
80.8\change{}\\
\midrule
10k &
87.0\change{\gain{1.2}} &
84.7\change{\gain{3.9}}\\
20k &
88.0\change{\gain{2.2}} &
84.5\change{\gain{3.7}}\\
40k &
89.4\change{\gain{3.6}} &
85.6\change{\gain{4.8}}\\
80k &
89.7\change{\gain{3.9}} &
85.9\change{\gain{5.1}}\\
$\sim$100k (day 1) &
\underline{90.5}\change{\gain{4.7}} &
\underline{86.0}\change{\gain{5.2}}\\
$\sim$500k (week 1) &
\textbf{92.5}\change{\gain{6.7}} &
\textbf{86.1}\change{\gain{5.3}}\\
\bottomrule
\end{tabular*}
\noteunder{Counts include newly accepted examples. No manual labels were added during evolution.}
\end{minipage}
\end{table}

After one week and approximately 500k accepted examples, accuracy increased from 85.8\% to 92.5\% on Uni-Parser Bench and from 80.8\% to 86.1\% on BioVista. The timing of the gains differed. BioVista gained 3.9 points in the first 10k examples, and reached 86.0\% by the end of day~1, accounting for 5.2 of its eventual 5.3-point gain. Uni-Parser Bench continued to improve over the following six days, gaining another 2.0 points as the number of accepted examples grew from approximately 100k to 500k.

\subsection{Comparison with earlier recognizers}

Table~\ref{tab:main} compares \model{} with MolScribe, two MolParser-Mobile variants, and two earlier 216M MolParser baselines sharing the same architecture. Reported manual label counts reflect direct annotation effort. For \model{}, this count is zero across both pretraining and self-evolution, as all supervision comes from synthetic drawings, consensus pseudo-labels, and automated auditing.

\begin{table}[!ht]
\centering
\caption{Recognition accuracy across four OCSR benchmarks.}
\label{tab:main}
\reporttable
\begin{tabular*}{\linewidth}{@{\extracolsep{\fill}}lrrcccc@{}}
\toprule
\textbf{Model} &
\textbf{Params} &
\textbf{H-Labels} &
\textbf{Uni-Parser Bench} &
\textbf{BioVista} &
\textbf{WildMol-10k} &
\textbf{USPTO*}\\
\midrule
MolScribe~\cite{qian2023molscribe} &
94M & 680k & 41.7 & 45.5 & 73.1 & 93.1\\
MolParser~\cite{fang2025molparser} &
216M & 405k & 80.0 & 70.3 & 76.9 & 93.0\\
MolParser 1.5~\cite{fang2025uni} &
216M & 91.2k & \underline{88.6} & 78.6 &
\textbf{80.8} & \underline{94.2}\\
MolParser-Mobile~\cite{fang2026molparser} &
9.98M & 91.2k & 82.3 & 80.1 & 73.4 & 83.6\\
MolParser-Mobile-V2~\cite{fang2026molparser} &
10.0M & 91.2k & 85.0 & \underline{82.0} & 76.2 & 90.9\\
\midrule
\textbf{\model{}} &
216M & 0 & \textbf{92.5} & \textbf{86.1} &
\underline{80.4} & \textbf{94.7}\\
\bottomrule
\end{tabular*}
\noteunder{H-Labels denotes the number of directly human-annotated training examples. For \model{}, zero indicates that no new manual labels are added across pretraining or self-evolution.}
\end{table}

With the same architecture, \model{} outperforms the original MolParser by 12.5 percentage points on Uni-Parser Bench, 15.8 on BioVista, 3.5 on WildMol-10k, and 1.7 on USPTO*. It sets a new state of the art on Uni-Parser Bench and BioVista by a wide margin.

\subsection{Transfer to lightweight models}
We further test whether self-evolved supervision transfers to compact architectures by fine-tuning the open-source MolParser-Mobile-V2~\cite{fang2026molparser} on 500k self-evolved examples curated by \model{}. As shown in Table~\ref{tab:mobile_evo}, this continued fine-tuning improves accuracy across all four benchmarks while preserving the original throughput of 1296 molecule images/s on a single RTX-4090D GPU. Specifically, accuracy increases by 3.6 percentage points on Uni-Parser Bench, 2.7 on BioVista, 1.4 on WildMol-10k, and 0.7 on USPTO*, confirming effective cross-scale transfer.

\begin{table}[!ht]
\centering
\caption{Recognition accuracy (\%) and inference throughput of lightweight MolParser-Mobile variants before and after fine-tuning with 500k self-evolved examples from \model{}, compared with MolScribe.}
\label{tab:mobile_evo}
\reporttable
\resizebox{\linewidth}{!}{
\begin{tabular}{lcccccc}
\toprule
\textbf{Model} & \textbf{Params} & \textbf{Throughput} & \textbf{Uni-Parser Bench} & \textbf{BioVista} & \textbf{WildMol-10k} & \textbf{USPTO*} \\
\midrule
MolScribe~\cite{qian2023molscribe} & 93.7M & 16.5~it/s & 41.7 & 45.5 & 73.1 & \textbf{93.1} \\
MolParser-Mobile~\cite{fang2026molparser} & 9.98M & 1520~it/s & 82.3 & 80.1 & 73.4 & 83.6 \\
\midrule
MolParser-Mobile-V2~\cite{fang2026molparser} & 10.0M & 1296~it/s & \underline{85.0} & \underline{82.0} & \underline{76.2} & 90.9 \\
MolParser-Mobile-V2 \textbf{w/ Evo} & 10.0M & 1296~it/s & \textbf{88.6} \textcolor{green!50!black}{(+3.6)} & \textbf{84.7} \textcolor{green!50!black}{(+2.7)} & \textbf{77.6} \textcolor{green!50!black}{(+1.4)} & \underline{91.6} \textcolor{green!50!black}{(+0.7)} \\
\bottomrule
\end{tabular}}
\end{table}
\section{Online Service and API Access}
\label{sec:usage}

\model{} is deployed on the Uni-Parser platform (\url{https://uniparser.dp.tech/}), supporting both interactive browser-based inspection and programmatic inference.

\paragraph{Web Interface.}
Users can sign in with a Bohrium account to upload molecular images directly in the browser. The web interface displays recognized chemical structures alongside their predicted E-SMILES~2.0 sequences, enabling zero-setup visual inspection and verification.

\paragraph{Python SDK.}
For automated workflows, users can generate an API key from their Bohrium account settings and configure the \texttt{UNIPARSER\_API\_KEY} environment variable. After installing the client package, molecular images can be parsed programmatically:

\begin{lstlisting}[style=codeblock, language=bash]
# 1. Install the MolParser client SDK
$ pip install git+https://github.com/dptech-corp/MolParser.git

# 2. Set the API key obtained via Bohrium login on Uni-Parser
$ export UNIPARSER_API_KEY="your_api_key"
\end{lstlisting}

\begin{lstlisting}[style=codeblock, language=Python]
# 3. Parse molecular images via the Python SDK
import os
from molparser import MolParser

parser = MolParser(uniparser_key=os.environ["UNIPARSER_API_KEY"])
image_results = parser.parse("mol.png")
\end{lstlisting}

\section{Discussion}

The MolParser series, from MolParser~\cite{fang2025molparser} and MolParser 1.5~\cite{fang2025uni} to \model{}, has been deployed for large-scale OCSR workflows. As of late 2026, the MolParser series had processed more than 10 billion molecular diagrams in total, the largest cumulative volume reported for an OCSR system to our knowledge. Its average monthly throughput of 974 million diagrams corresponds to an annualized rate of 11.7 billion.

Compared to the original MolParser, MolParser-2-Evo improves recognition accuracy by 12.5 and 15.8 percentage points on Uni-Parser Bench and BioVista, respectively, establishing a new state of the art. An expert review of over 200 failure cases across these benchmarks reveals that the majority of nominal errors are, in fact, chemically valid predictions. These discrepancies primarily stem from divergent annotation conventions that automated evaluation scripts fail to canonicalize as equivalent. Once ground-truth annotation noise and inherent image ambiguity are discounted, only a minor fraction represent genuine recognition failures.

Our current self-evolution experiments use an internal dataset. Next, we will scale this pipeline to privacy-preserving online inference on user-submitted documents. This will let us evaluate how real-world diagram volume and diversity affect held-out accuracy while expanding E-SMILES structural coverage.
\bibliographystyle{unsrt}
{\fontsize{9.5}{11.2}\selectfont\setlength{\parskip}{1pt}\bibliography{references}}
\appendix
\clearpage\section{Examples and Comparisons}
\label{app:comparison}
\subsection{Qualitative comparison on published inputs}
\newcommand{\yesmark}{\textcolor{gainink}{\Large$\checkmark$}}
\newcommand{\nomark}{\textcolor{lossink}{\Large$\times$}}
\newcommand{\galleryhead}[1]{\barsub{#1}\noindent\coltitle{F3F5F6}{.25\linewidth}{Input image}\coltitle{DBEAF4}{.25\linewidth}{MolScribe}\coltitle{E6E3F2}{.25\linewidth}{MolParser 1.0}\coltitle{C9DFEE}{.25\linewidth}{\textbf{MolParser-2-Evo}}\par}
\newcommand{\cellpic}[2]{\begin{minipage}[c][84pt][c]{.25\linewidth}\centering\includegraphics[width=.90\linewidth,height=72pt,keepaspectratio]{figures/cases/case-#1.png}\end{minipage}\llap{\raisebox{-37pt}[0pt][0pt]{#2\hspace{3pt}}}}
\newcommand{\rowpics}[7]{\noindent\cellpic{#1}{}\cellpic{#2}{#5}\cellpic{#3}{#6}\cellpic{#4}{#7}\par}
\newcommand{\subline}[1]{\vspace{1pt}{\color{black!26}\hrule height .35pt}\vspace{4pt}{\centering\fontsize{9}{11}\selectfont\itshape #1\par}\vspace{6pt}}
\setlength{\parskip}{0pt}
\galleryhead{Stereochemistry}
\rowpics{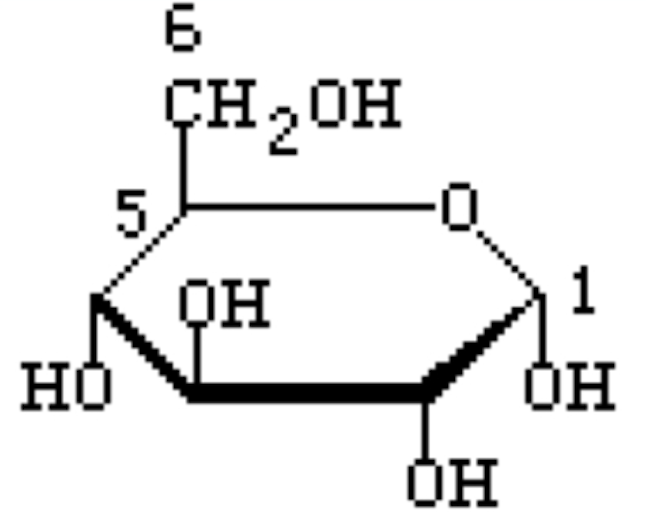}{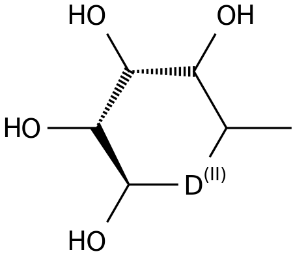}{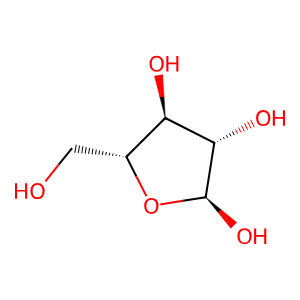}{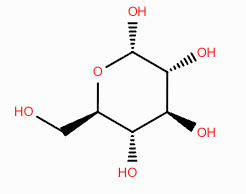}{\nomark}{\nomark}{\yesmark}
\subline{Six-membered sugar ring with an exocyclic hydroxymethyl group}
\rowpics{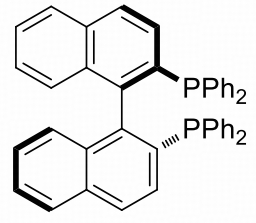}{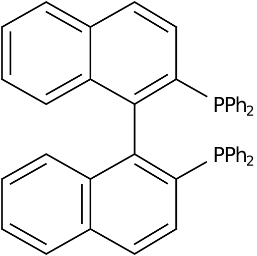}{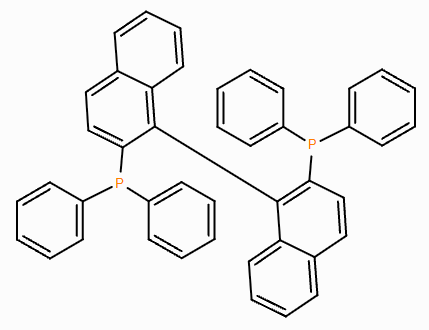}{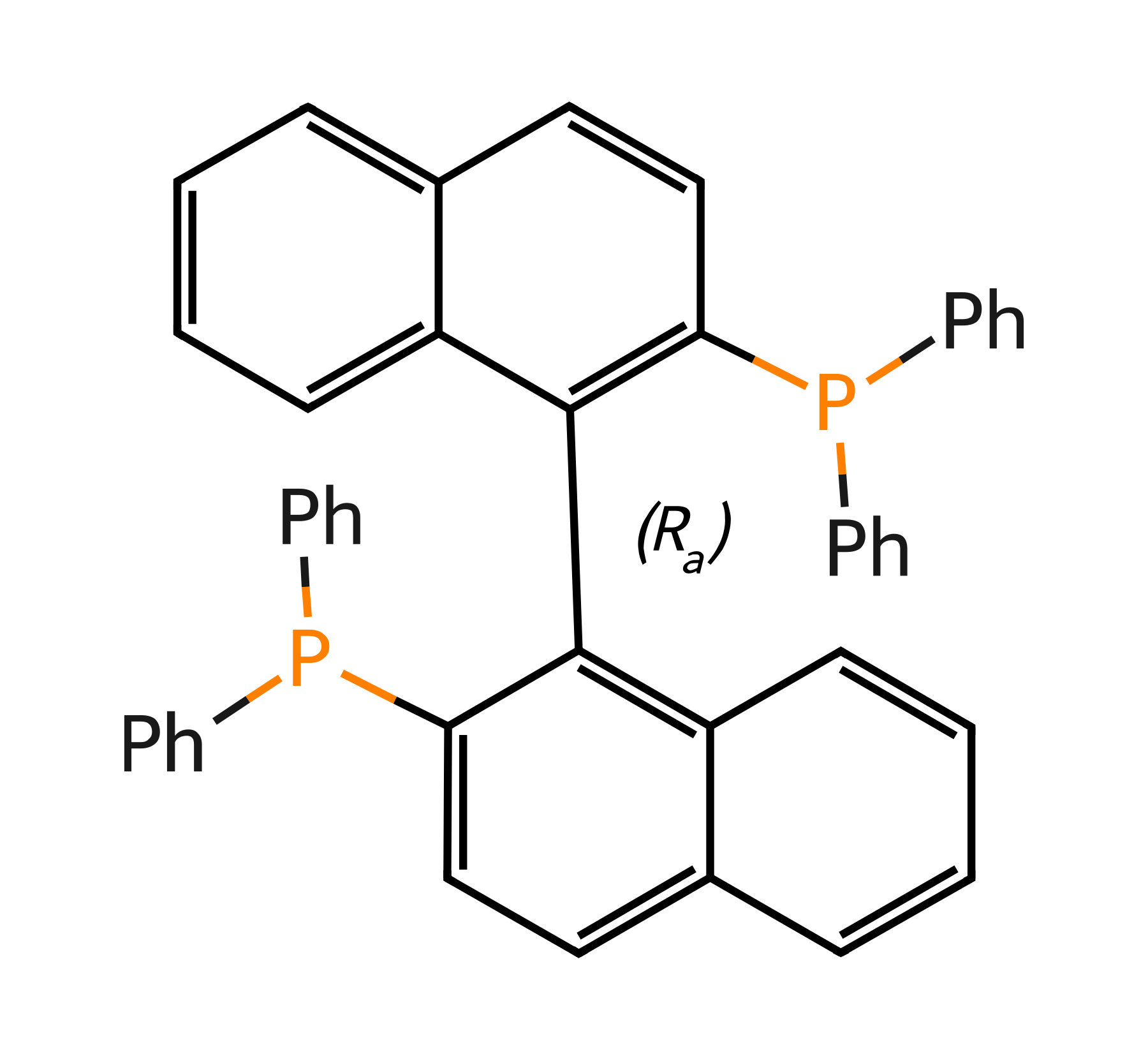}{\nomark}{\nomark}{\yesmark}
\subline{Explicit axial descriptor at the biaryl bond}
\medskip
\galleryhead{Markush structures and abstract connections}
\rowpics{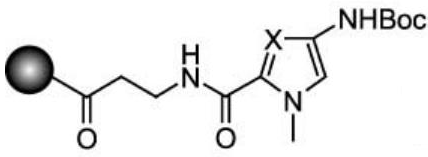}{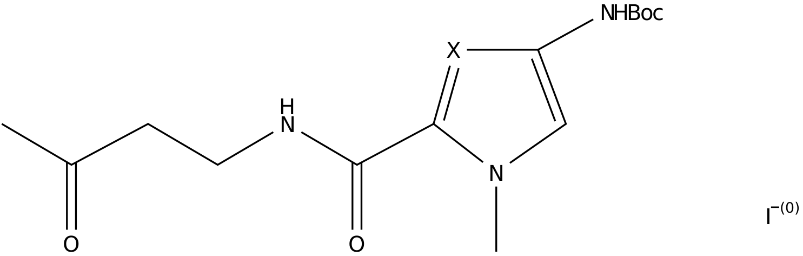}{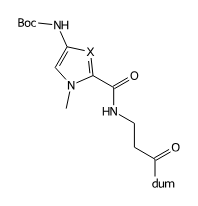}{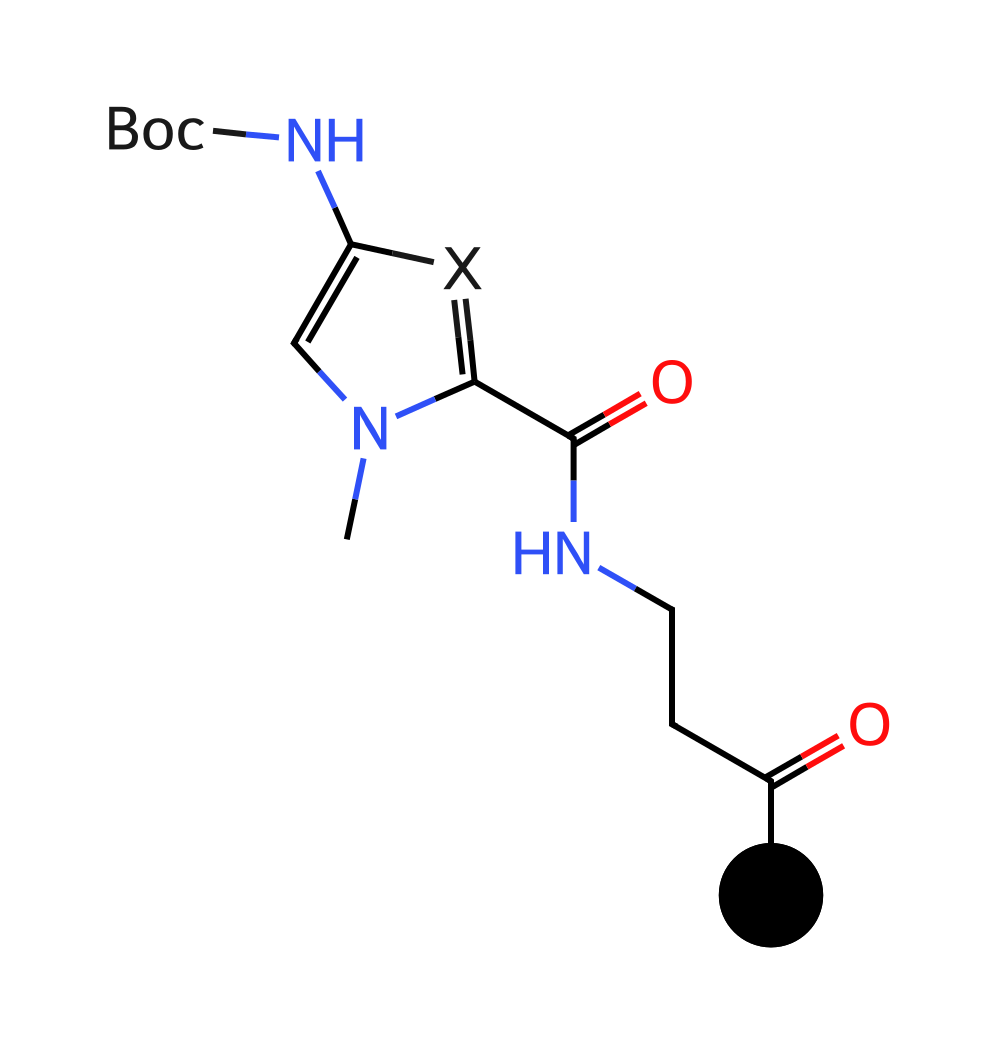}{\nomark}{\nomark}{\yesmark}
\subline{Filled endpoint symbol at the carbonyl group}
\rowpics{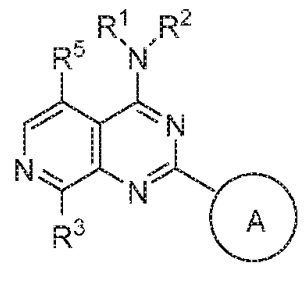}{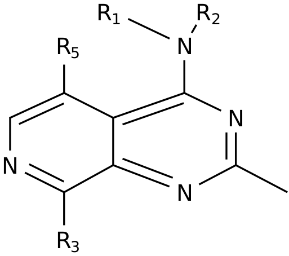}{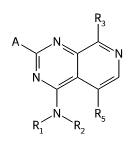}{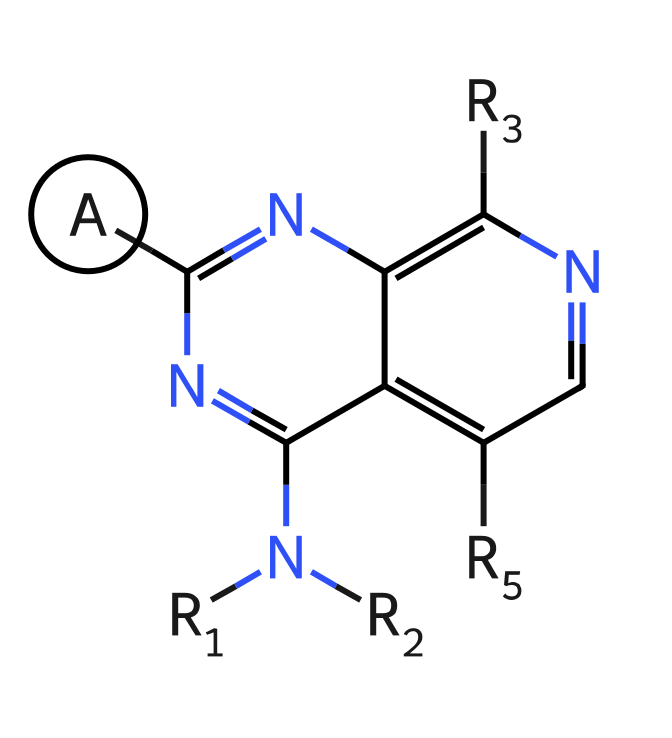}{\nomark}{\nomark}{\yesmark}
\subline{Circled A retained as an abstract ring}
\rowpics{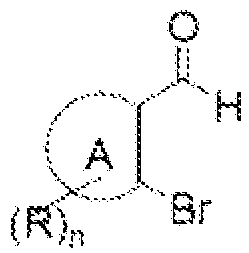}{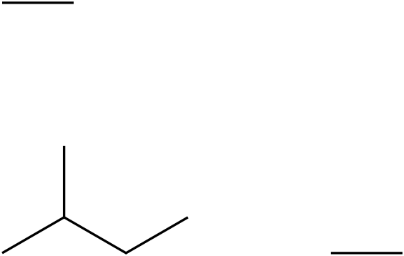}{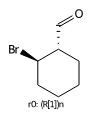}{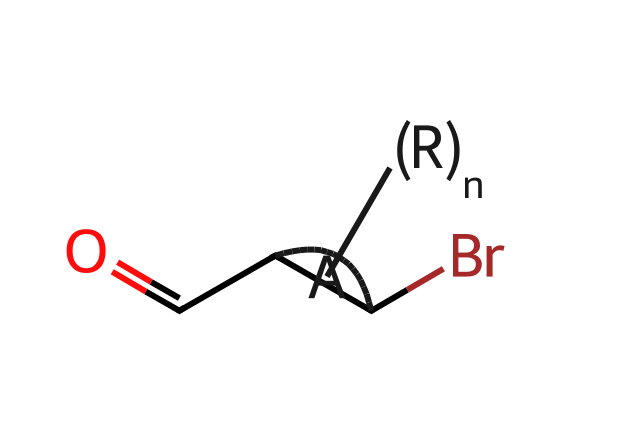}{\nomark}{\nomark}{\yesmark}
\subline{Virtual arc A carrying a variable substituent}
\vfill

\clearpage
\subsection{Repeating units and difficult drawings}
\renewcommand{\cellpic}[2]{\begin{minipage}[c][101pt][c]{.25\linewidth}\centering\includegraphics[width=.92\linewidth,height=88pt,keepaspectratio]{figures/cases/case-#1.png}\end{minipage}\llap{\raisebox{-44pt}[0pt][0pt]{#2\hspace{3pt}}}}
\galleryhead{Local substructure replication}
\rowpics{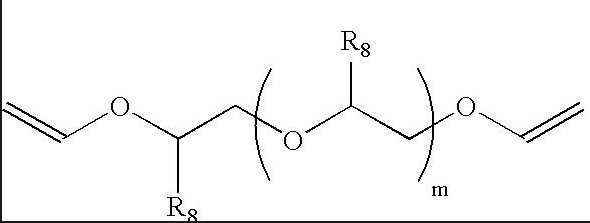}{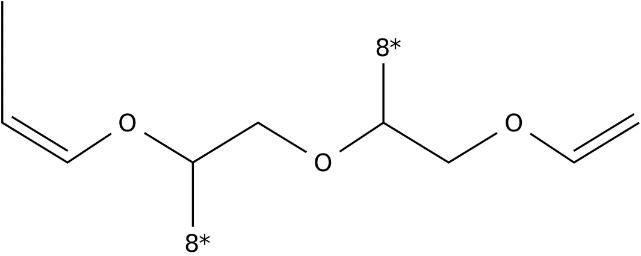}{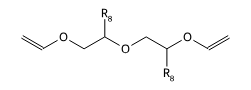}{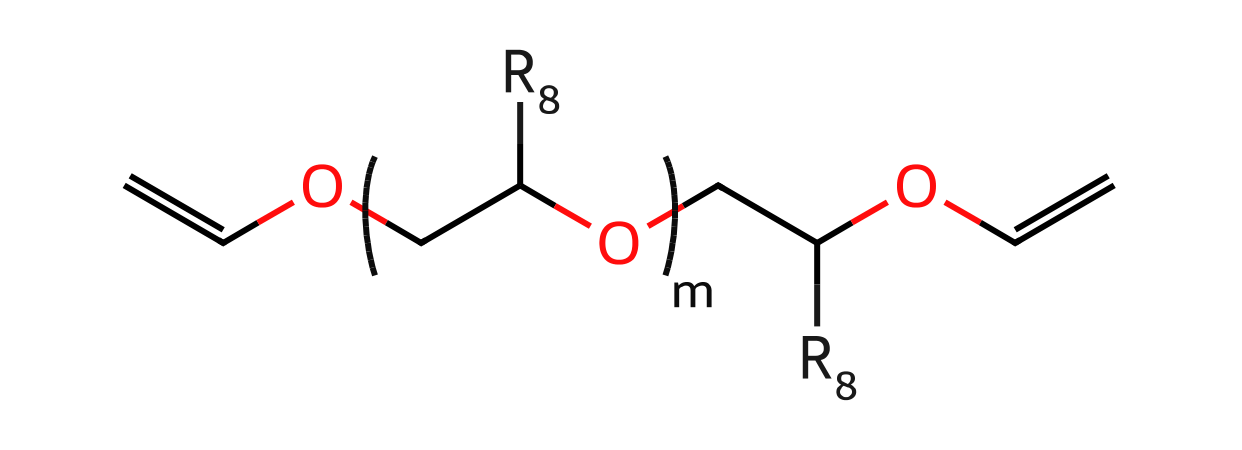}{\nomark}{\nomark}{\yesmark}
\subline{Local parentheses and the variable $m$ retained within a longer chain}
\medskip
\galleryhead{Polymers}
\rowpics{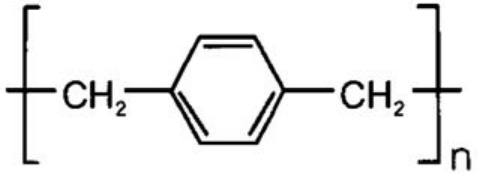}{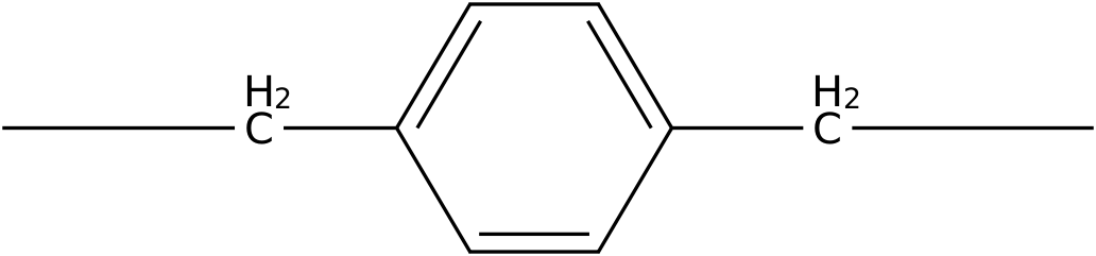}{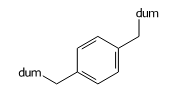}{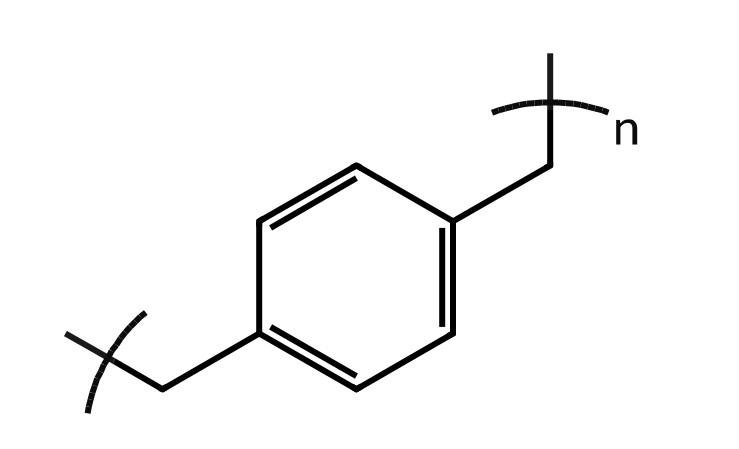}{\nomark}{\nomark}{\yesmark}
\subline{Polymer boundaries and subscript $n$ retained together}
\medskip
\galleryhead{Handwritten structures}
\rowpics{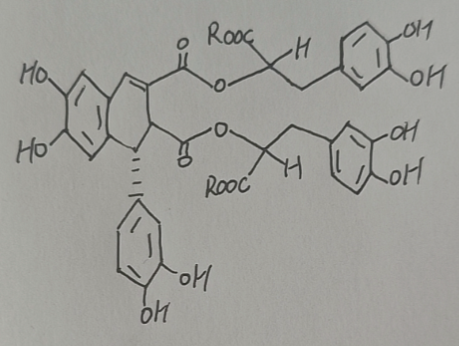}{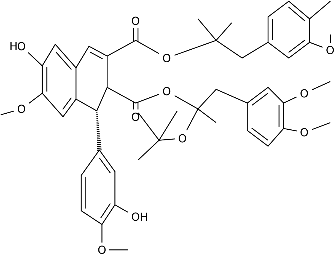}{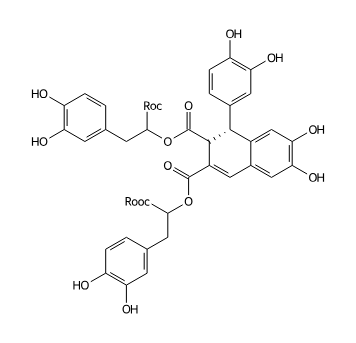}{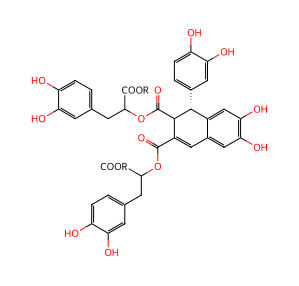}{\nomark}{\nomark}{\yesmark}
\subline{Both handwritten COOR groups retained as labels}
\medskip
\galleryhead{Cyclic peptides}
\rowpics{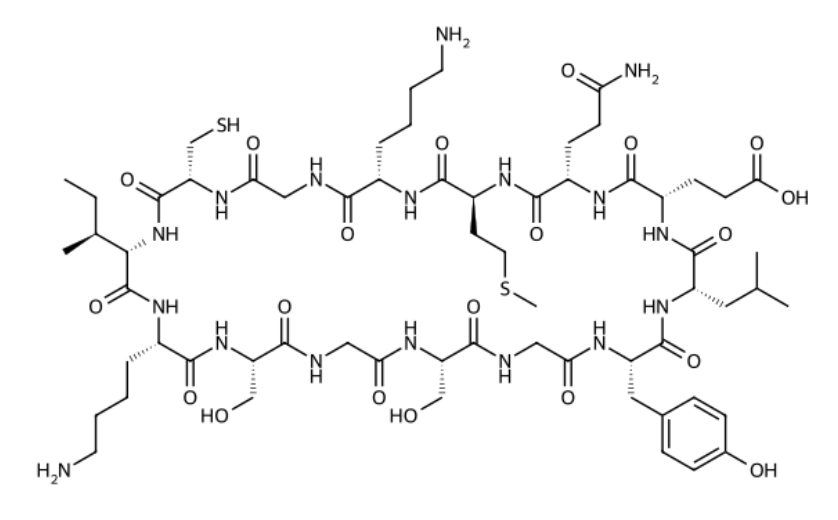}{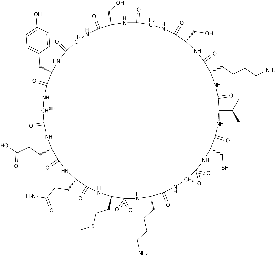}{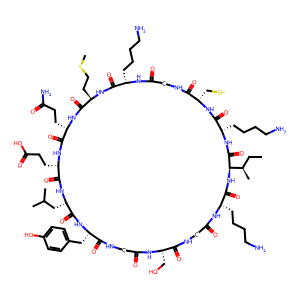}{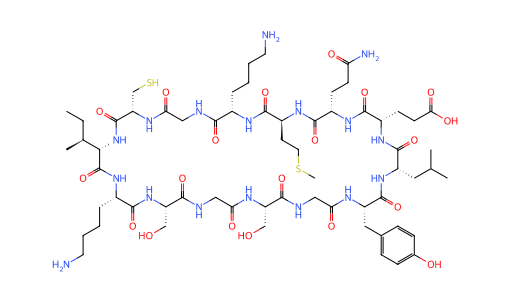}{\nomark}{\nomark}{\yesmark}
\subline{Full cyclic peptide scaffold retained}
\vfill

\setlength{\parskip}{4pt}

\clearpage\section{E-SMILES 2.0 Reference}
\label{app:source}
\subsection{Sequence structure and indexing}
\label{app:base}
E-SMILES represents a molecular diagram as \texttt{BASE<sep>EXTENSION}, where each extension record is indexed against the exact atom traversal of the \texttt{BASE} SMILES string; the separator \texttt{<sep>} is retained even when the extension field is empty. 
\begin{center}
\reporttable
\begin{tabular*}{\linewidth}{@{\extracolsep{\fill}}lll@{}}
\toprule
\textbf{Drawing} & \textbf{Complete sequence} & \textbf{Interpretation}\\\midrule
Ethanol & \texttt{CCO\esmark{<sep>}} & No additional record\\
Vinyl--Me & \texttt{C=C*<sep>\esmark{<a>2:Me</a>}} & Me abbreviates a methyl group\\
Vinyl--R & \texttt{C=C*<sep>\esmark{<a>2:R</a>}} & R remains variable\\
\bottomrule
\end{tabular*}
\end{center}
Explicit atoms in \texttt{BASE} (including \texttt{*}) are zero-indexed in traversal order, whereas bond symbols, parentheses, and ring-closure digits do not increment the atom count. Ring indices refer to rings perceived from the base graph, while virtual arcs maintain a separate identifier namespace; canonicalizing or rewriting \texttt{BASE} therefore requires remapping all dependent indices.

\newcommand{\entry}[5][11pt]{\par\noindent\begin{minipage}[c][#2][c]{.28\linewidth}\centering\includegraphics[width=.88\linewidth,height=\dimexpr#2-#1\relax,keepaspectratio]{figures/#3}\end{minipage}\hfill\begin{minipage}[c]{.69\linewidth}\raggedright\chemcode{#4}\par\smallskip{\fontsize{10}{11.7}\selectfont #5\par}\end{minipage}\par{\color{black!22}\hrule height .35pt}}

\entry{62pt}{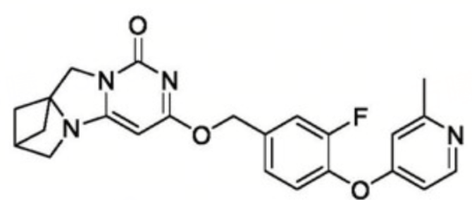}{Cc1cc(Oc2ccc(COc3cc4n(c(=O)n3)CC35CC(CN43)C5)cc2F)ccn1\esmark{<sep>}}{Because all atoms and bonds in this polycyclic scaffold are explicitly specified, no extension record follows \texttt{<sep>}.}
\subsection{Named groups and abstract rings}
\label{app:objects}
The original format distinguishes a variable group at a known atom from a ring whose internal structure is unspecified \cite{fang2025molparser}. 
\begingroup\setlength{\parskip}{0pt}
\entry{73pt}{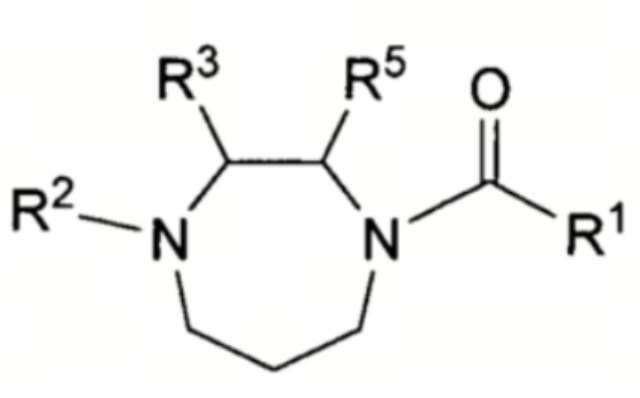}{*C(=O)N1CCCN(*)C(*)C1*<sep>\\\esmark{<a>0:R[1]</a><a>8:R[2]</a>\\<a>10:R[3]</a><a>12:R[5]</a>}}{Placeholders at indices 0, 8, 10, and 12 carry $R^{1}$, $R^{2}$, $R^{3}$, and $R^{5}$, whose group numbers follow the source labels rather than the traversal order.}
\entry{86pt}{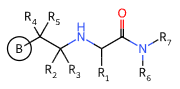}{*C(NC(*)(*)C(*)(*)*)C(=O)N(*)*<sep>\\<a>0:R[1]</a><a>4:R[3]</a><a>5:R[2]</a>\\<a>7:R[5]</a><a>8:R[4]</a>\esmark{<c>9:B</c>}\\<a>13:R[7]</a><a>14:R[6]</a>}{The circled B denotes an abstract ring at placeholder~9, while the seven R substituents are encoded as separate atom-indexed \texttt{<a>} records.}
\endgroup
\subsection{Special Markush groups}
\entry{73pt}{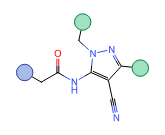}{*CC(=O)Nc1c(C\#N)c(*)nn1C*<sep>\\\esmark{<a>0:<id>[blue]</a><a>10:<id>[green]</a>\\<a>14:<id>[green]</a>}}{One blue and two green colored beads occupy distinct attachment sites, preserving visual group distinctions without assigning a specific chemical formula.}
\begingroup\setlength{\parskip}{0pt}
\barsub{Three meanings of the same placeholder}
\newcommand{\vinylcase}[2]{\begin{minipage}[t]{.33\linewidth}\centering
\begin{minipage}[c][29pt][c]{\linewidth}\centering\includegraphics[width=.42\linewidth,height=21pt,keepaspectratio]{figures/cases/#1.png}\end{minipage}\par
{\fontsize{8.25}{9.5}\selectfont\ttfamily C=C*<sep>\esmark{#2}\par}\end{minipage}}
\noindent\vinylcase{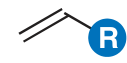}{<a>2:R</a>}\hfill\vinylcase{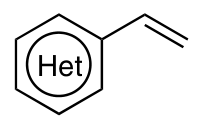}{<c>2:Het</c>}\hfill\vinylcase{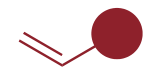}{<a>2:<id>[red]</a>}\par
\endgroup
\noteunder{Throughout Appendix~\ref{app:source}, highlighted text (\esmark{red}) indicates the syntax construct under discussion, and multi-line sequences wrap without spaces. The bottom panel above contrasts three tag types on a shared vinyl scaffold.}

\clearpage\subsection{Attachment points and uncertain regions}
\label{app:changes}
E-SMILES~2.0 distinguishes fixed external connection ports (\texttt{<d>}), ring-level attachments with unspecified carbon positions (\texttt{<r>}), and virtual arcs (\texttt{<v>}) that expose their own referenceable identifiers.

\begingroup\setlength{\parskip}{0pt}
\barsub{Open connection}
\entry{75pt}{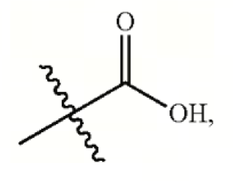}{*C(O)=O<sep>\esmark{<a>0:<dum></a>}\quad\textrm{(legacy)}\\{}*C(O)=O<sep>\esmark{<d>0:<dum></d>}\quad\textrm{(2.0)}}{A wave or bar crossing a terminal bond denotes an open attachment port; E-SMILES~2.0 replaces the legacy \texttt{<a>} wrapper with a dedicated \texttt{<d>} tag while retaining the endpoint index and \texttt{<dum>} payload.}
\entry{59pt}{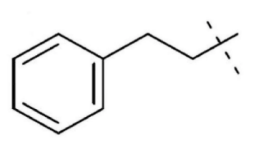}{*CCc1ccccc1<sep>\esmark{<d>0:<dum></d>}}{Although the marked connection port appears on the right of the drawing, the \texttt{BASE} traversal starts at that terminal wildcard and assigns it index~0.}
\medskip
\barsub{Ring attachments}
\entry{68pt}{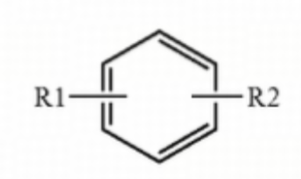}{c1ccccc1<sep>\esmark{<r>0:R[1]</r>}\esmark{<r>0:R[2]</r>}}{Two \texttt{<r>} records place $R^1$ and $R^2$ at unspecified carbons on ring~0; ring-closure digits in \texttt{BASE} only pair ring-closing bonds and do not denote the ring index.}
\entry{92pt}{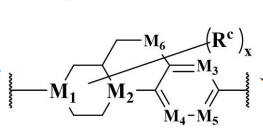}{*1(CC2C*C3=*C(*)=**=C3*2CC1)*<sep>\\<a>0:M[1]</a>\esmark{<r>0,1:R[c]?x</r>}<a>4:M[6]</a>\\<a>6:M[3]</a><d>8:<dum></d><a>9:M[5]</a>\\<a>10:M[4]</a><a>12:M[2]</a><d>15:<dum></d>}{A single multi-ring record allows the $x$ copies of $R^c$ to occupy eligible sites across rings~0 and~1, whereas two separate records would assign an independent count to each ring.}
\endgroup

\paragraph{A minimal two-ring example.}
In \texttt{c1ccc2ccccc2c1<sep>\esmark{<r>0,1:R[1]</r>}}, a single $R^1$ substituent may attach to either ring of naphthalene. Because ring enumeration depends on traversal order and the toolkit's ring-perception procedure, canonicalizing the base graph requires updating ring indices via atom-set correspondence.

\subsection{Virtual arcs and dependent labels}
\label{app:arc}
\begingroup\setlength{\parskip}{0pt}
\barsub{Abstract connections}
\entry{83pt}{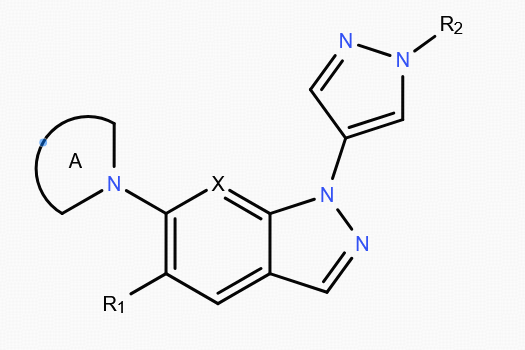}{c1(*)c(N(C)C)*c2n(-c3cn(*)nc3)ncc2c1<sep>\\\esmark{<v>0:A:[4:5]</v>}<a>1:R[1]</a>\\<a>6:X</a><a>12:R[2]</a>}{Virtual arc~A connects the two carbon branches at nitrogen~3 (endpoints~4 and~5) without introducing an explicit covalent bond between them.}
\entry{75pt}{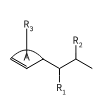}{C=CCC(C(C)*)*<sep><a>6:R[2]</a><a>7:R[1]</a>\\\esmark{<v>0:A:[0:2]</v>}\esmark{<r><v>0:R[3]</r>}}{The trailing \texttt{<r>} record targets virtual arc \texttt{<v>0} rather than a ring index, attaching $R^3$ to arc~A while $R^1$ and $R^2$ remain atom-bound; renumbering an arc updates any dependent references accordingly.}
\endgroup

\clearpage\subsection{Multiplicity, local replication, and polymers}
\label{app:repeat}
Repetition syntax in E-SMILES~2.0 depends on the structural scope of the count: building on substituent multiplicity and polymer tags in E-SMILES~1.0~\cite{fang2025molparser}, version~2.0 introduces bond-bounded internal fragments and explicit dual-port polymer units.

\begingroup\setlength{\parskip}{0pt}
\barsub{One site or substituent}
\entry[29pt]{81pt}{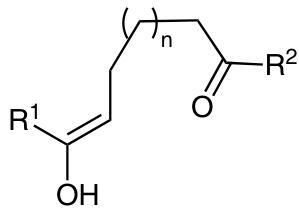}{O=[C](*)[CH2]*[CH2]/C=[C](/O)*<sep>\\<a>2:R[2]</a>\esmark{<a>4:CH2?n</a>}<a>9:R[1]</a>}{The subscript $n$ applies solely to the methylene unit at placeholder~4, leaving its two adjacent carbons outside the repeat.}
\entry{78pt}{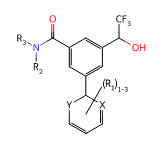}{*C(O)c1cc(C(=O)N(*)*)cc(-C2*=CC=C*2)c1<sep>\\<a>0:CF3</a><a>9:R[3]</a><a>10:R[2]</a>\\<a>14:X</a><a>18:Y</a>\esmark{<r>1:R[1]?1-3</r>}}{Ring~1 bears one to three instances of $R^1$ without replicating either the ring itself or the remainder of the scaffold.}
\endgroup

\subsubsection{Local substructure replication}
For an internal chain segment enclosed by brackets, each \texttt{[inside:outside]} pair in a \texttt{<g>} record specifies a bond crossing a bracket boundary. Removing the two crossing bonds isolates the connected subgraph containing the \texttt{inside} atoms (including any attached branches) as the repeating unit, where a count of $k$ denotes $k$ total copies; below, severing bonds 3--2 and 4--5 isolates atoms~3 and~4.

\begingroup\setlength{\parskip}{0pt}
\barsub{Internal fragments}
\entry{98pt}{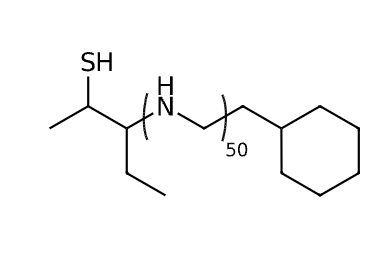}{CCC(NCCC1CCCCC1)C(C)S<sep>\\\esmark{<g>[3:2]:[4:5]:|Sg:50|</g>}}{Only the internal NH--CH$_2$ segment repeats 50 times, whereas the terminal thiol-bearing chain and cyclohexyl ring each appear once.}
\endgroup

\subsubsection{Whole polymer units}
\entry{86pt}{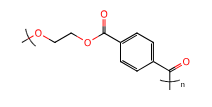}{*OCCOC(=O)c1ccc(C(*)=O)cc1<sep>\\\esmark{<d>0:<dum></d>}\esmark{<d>12:<dum></d>}\esmark{|Sg:n|}}{Whereas E-SMILES~1.0 placed \texttt{|Sg:n|} directly after \texttt{<sep>}, version~2.0 pairs the polymer suffix with explicit \texttt{<d>} port records at both open ends, recording any printed degree-of-polymerization symbol (e.g., $m$) or defaulting to \texttt{n} when unlabeled.}
\entry{95pt}{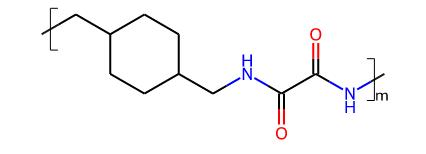}{*CC1CCC(CNC(=O)C(=O)N*)CC1<sep>\\\esmark{<d>0:<dum></d><d>13:<dum></d>|Sg:m|}}{Here the two open ports terminate at a methylene carbon (index~0) and an amide nitrogen (index~13), and the subscript $m$ spans the entire repeat unit between them.}

\clearpage\subsection{Stereogenic axes}
\label{app:axis}
The \texttt{<x>[i:j]:state</x>} record identifies a stereogenic axis by its two terminal reference atoms ordered with $i<j$ (a convention that makes serialization deterministic without affecting stereochemical handedness), using \texttt{Ra} and \texttt{Sa} for the absolute axial configuration.

\barsub{Biaryl axis}
\entry{106pt}{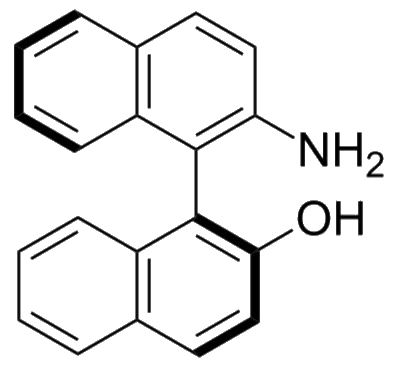}{Nc1ccc2ccccc2c1-c1c(O)ccc2ccccc12<sep>\\\esmark{<x>[10:11]:Sa</x>}}{The two atoms flanking the inter-ring bond have indices 10 and 11, and \texttt{Sa} specifies the axial configuration. Reversing the base traversal requires remapping the endpoints while retaining the absolute configuration.}

\begin{center}
\reporttable
\begin{tabular*}{\linewidth}{@{\extracolsep{\fill}}ll@{}}
\toprule
\textbf{Structural class} & \textbf{Reference atoms for an identified axis}\\\midrule
Biaryl & The two carbons of the inter-ring bond\\
Aryl--alkenyl & Aryl and vinyl carbons of the hindered single bond\\
Aryl amide or imide & Aryl carbon and nitrogen of the hindered C--N bond\\
Allene or suitable cumulene & Terminal atoms of the collinear system\\
Alkylidenecycloalkane & Ring attachment atom and terminal alkene atom\\
Spiro system & Scaffold-specific references across the shared center\\
\bottomrule
\end{tabular*}
\end{center}
The reference atom pair must uniquely identify a genuine stereogenic axis rather than an ordinary single bond or arbitrary distant atoms; when a diagram depicts an axially chiral scaffold without sufficient 3D wedge or dash cues to fix its handedness, the configuration state is recorded as \texttt{?} (unassigned).

\subsection{Additional examples from the extended specification}
\label{app:supplement}
\noindent\begin{minipage}[t]{.488\linewidth}
\includegraphics[width=\linewidth]{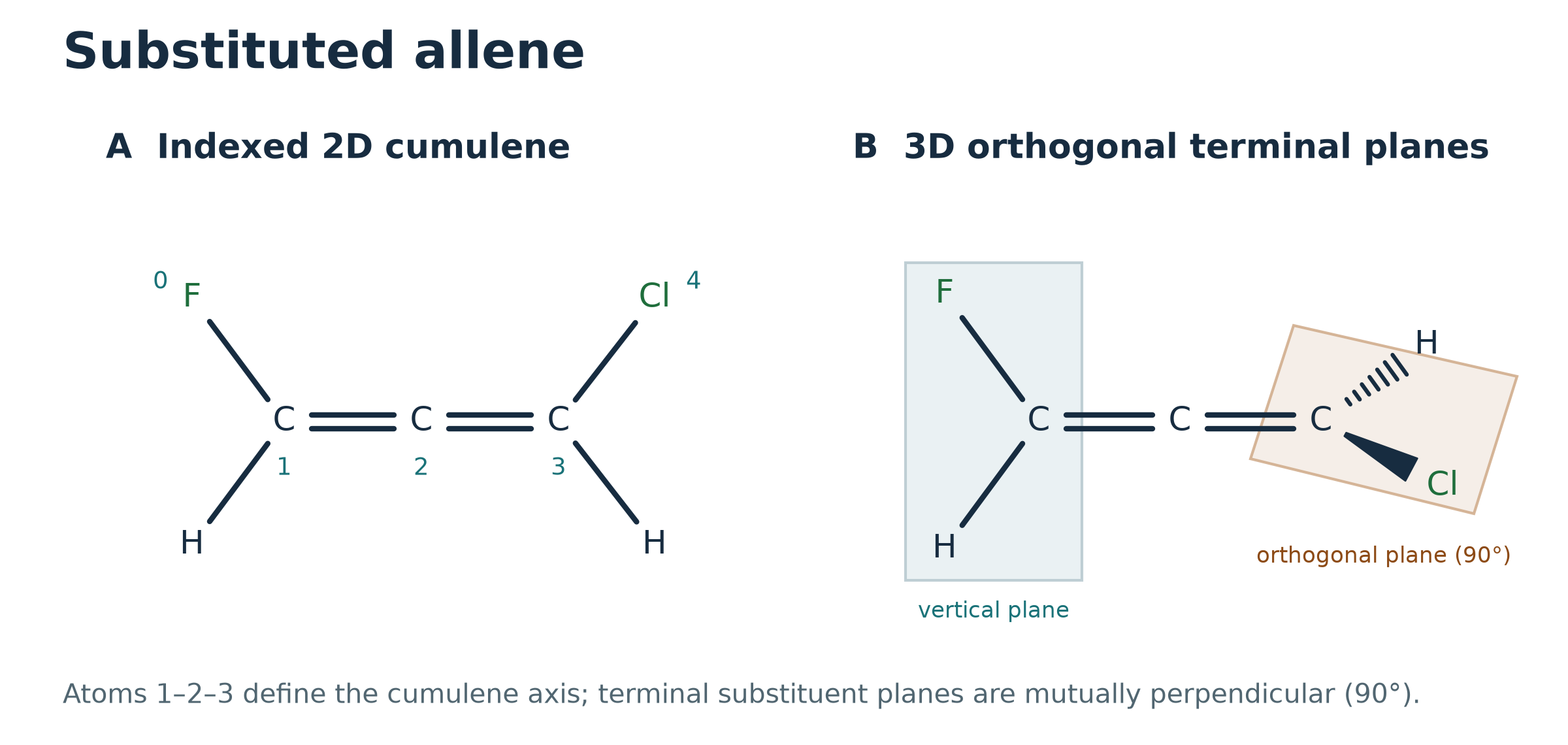}\par
\centering\chemcode{FC=C=CCl<sep>\esmark{<x>[1:3]:?</x>}}\par\smallskip\raggedright\small\textbf{Allene.} Atoms 1 and 3 span the cumulene axis; because the 2D input omits wedges, \texttt{?} leaves the axial handedness unassigned.
\end{minipage}\hfill
\begin{minipage}[t]{.488\linewidth}
\includegraphics[width=\linewidth]{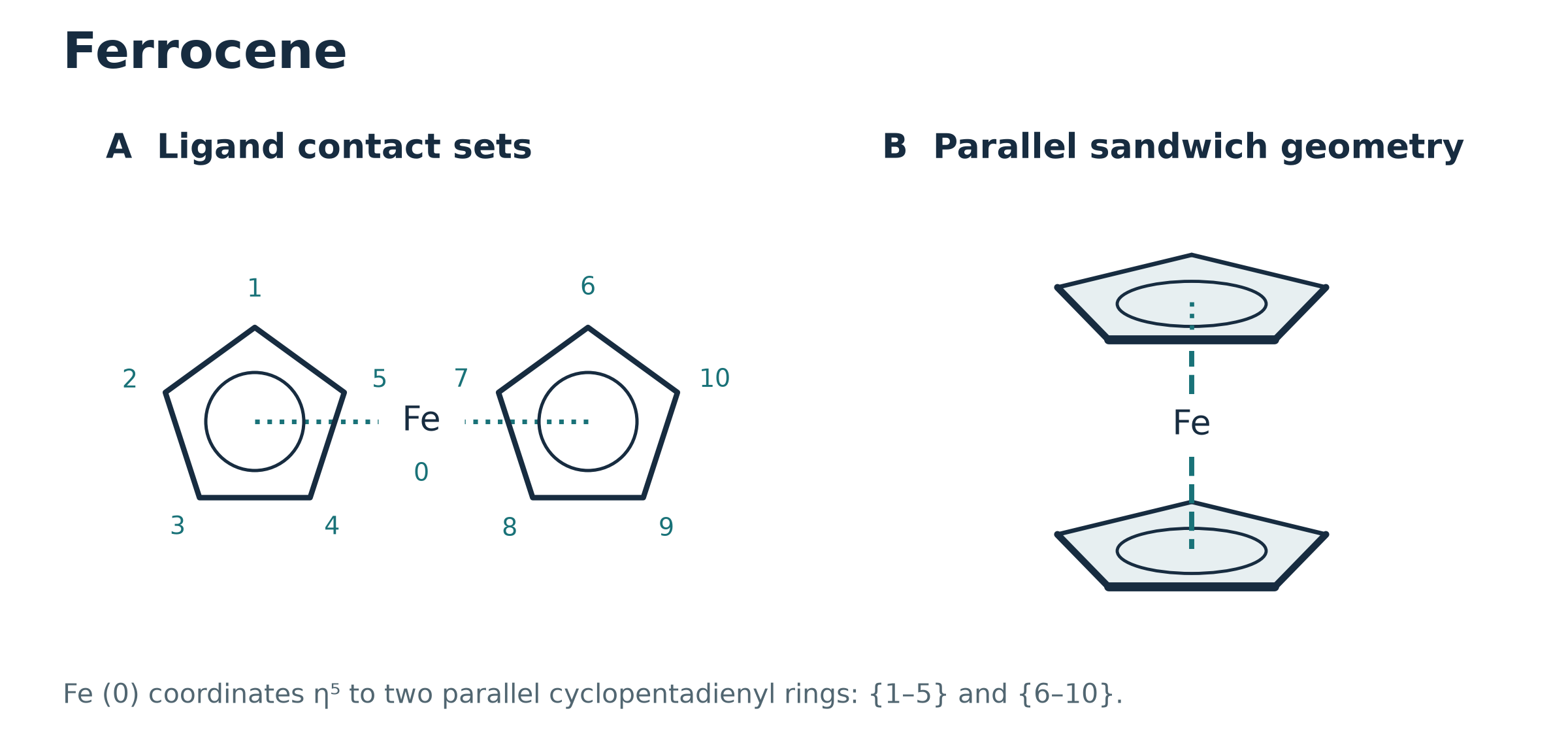}\par
\raggedright\small\textbf{Ferrocene.} Iron occupies index~0 and coordinates to two separate five-carbon cyclopentadienyl contact sets.
\end{minipage}

\paragraph{Multicenter coordination.}
The extended specification encodes haptic coordination in an \texttt{<eta>} record containing the metal index, a sorted list of coordinated ligand atom indices, and the hapticity count (which may cover a full ring, as in ferrocene below, or a ring subset).
\begin{center}
\chemcode{[Fe+2].[cH-]1cccc1.[cH-]1cccc1<sep>\\\esmark{<eta>0:[1,2,3,4,5]:5</eta>}\esmark{<eta>0:[6,7,8,9,10]:5</eta>}}
\end{center}
\noindent\textbf{Scope.} Haptic coordination alone does not imply planar chirality, which instead uses a dedicated \texttt{<p>} record specifying a planar reference core and an out-of-plane pilot atom. These extended coordination and planar tags are part of the specification update and are not evaluated in the current benchmark suite.

\clearpage
\subsubsection{Coordination and stereochemical examples}
The upper pair illustrates \texttt{<eta>} and \texttt{<p>} extension records for $\pi$-coordination and planar chirality, whereas the lower pair relies directly on \texttt{BASE} SMILES stereodescriptors.

\newcommand{\suppfigure}[2]{%
  \noindent\begin{minipage}[c][112pt][c]{\linewidth}\centering
    \includegraphics[width=\linewidth,height=108pt,keepaspectratio]{figures/atlas/#1.png}%
  \end{minipage}\par
  \smallskip\noindent\textbf{#2}\par
}
\noindent\begin{minipage}[t]{.482\linewidth}
\suppfigure{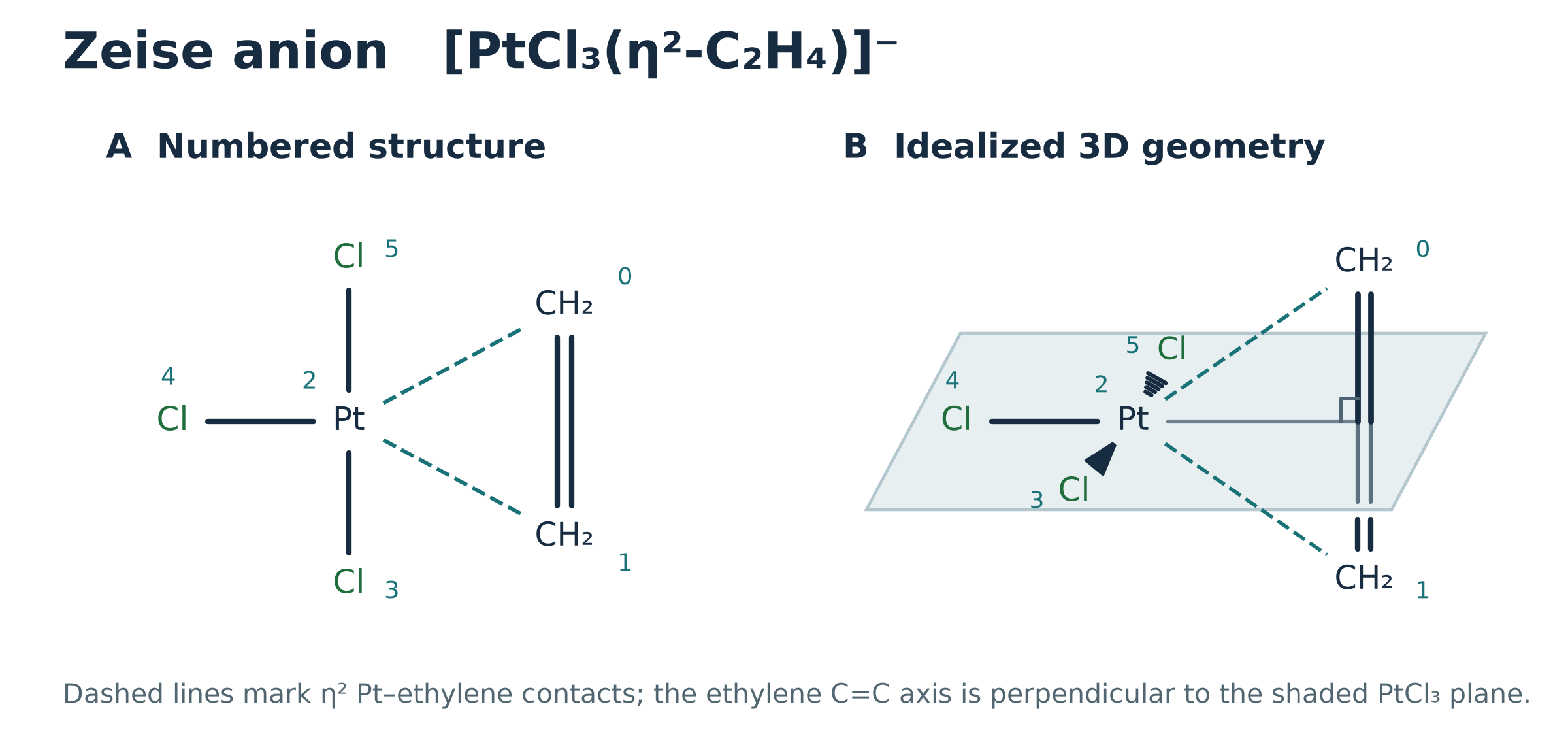}{Side-on ethylene coordination}
\noindent\chemcode{C=C.[Pt-](Cl)(Cl)Cl<sep>\\\esmark{<eta>2:[0,1]:2</eta>}}\par
\smallskip
\noindent In Zeise's anion, \texttt{<eta>} links Pt (index~2) to the two $\eta^2$-coordinated ethylene carbons (indices~0 and~1), while the disconnected \texttt{BASE} components retain the C=C double bond and three Pt--Cl bonds.
\end{minipage}\hfill
\begin{minipage}[t]{.482\linewidth}
\suppfigure{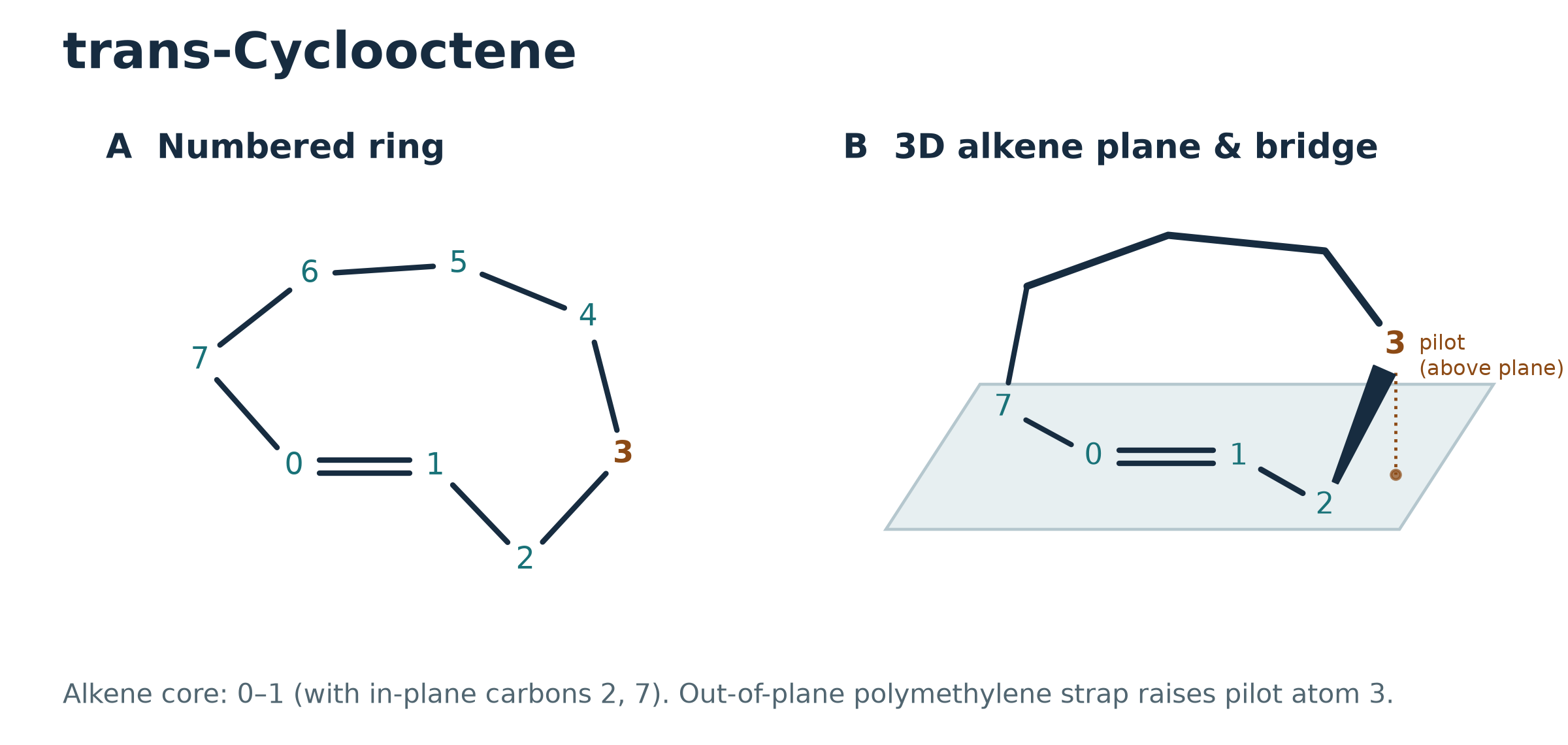}{Planar reference in trans-cyclooctene}
\noindent\chemcode{C1=C/CCCCCC/1<sep>\\\esmark{<p>[3:[0,1]]:?</p>}}\par
\smallskip
\noindent While \texttt{BASE} specifies the \textit{trans} double-bond geometry, the \texttt{<p>} record pairs the alkene core (atoms~0 and~1) with out-of-plane bridge carbon~3 as the pilot atom, leaving planar handedness unassigned (\texttt{?}).
\end{minipage}

\vspace{15pt}\noindent{\color{black!22}\rule{\linewidth}{.35pt}}\par\vspace{14pt}

\noindent\begin{minipage}[t]{.482\linewidth}
\suppfigure{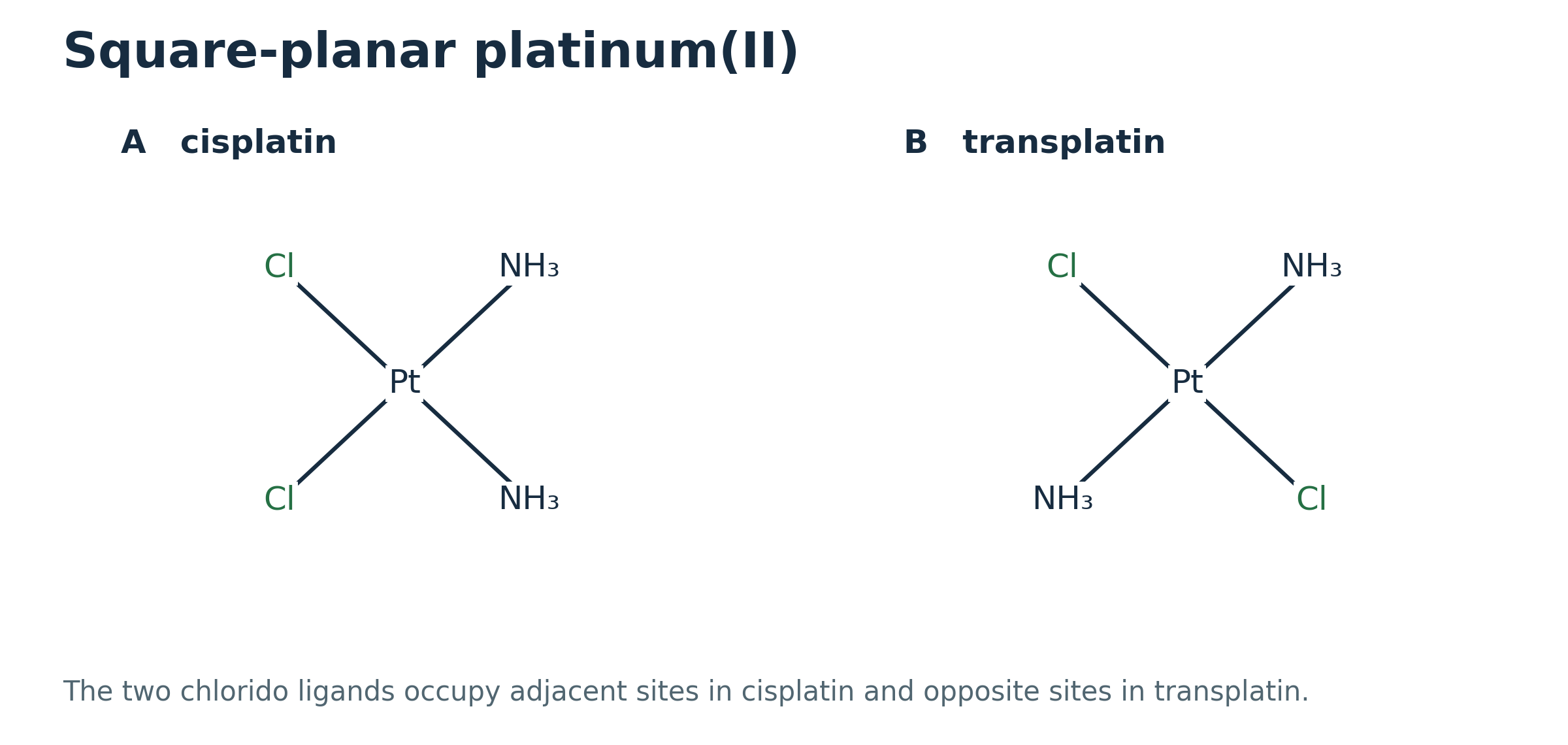}{Square-planar cis and trans geometry}
\noindent\chemcode{Cl[Pt\esmark{@SP1}](Cl)(<-[NH3])<-[NH3]<sep>\\
Cl[Pt\esmark{@SP2}](Cl)(<-[NH3])<-[NH3]<sep>}\par
\smallskip
\noindent RDKit's \texttt{@SP1} and \texttt{@SP2} descriptors distinguish \textit{cis}- and \textit{trans}-square-planar coordination relative to the written ligand traversal order, and must be permuted whenever ligand order changes.
\end{minipage}\hfill
\begin{minipage}[t]{.482\linewidth}
\suppfigure{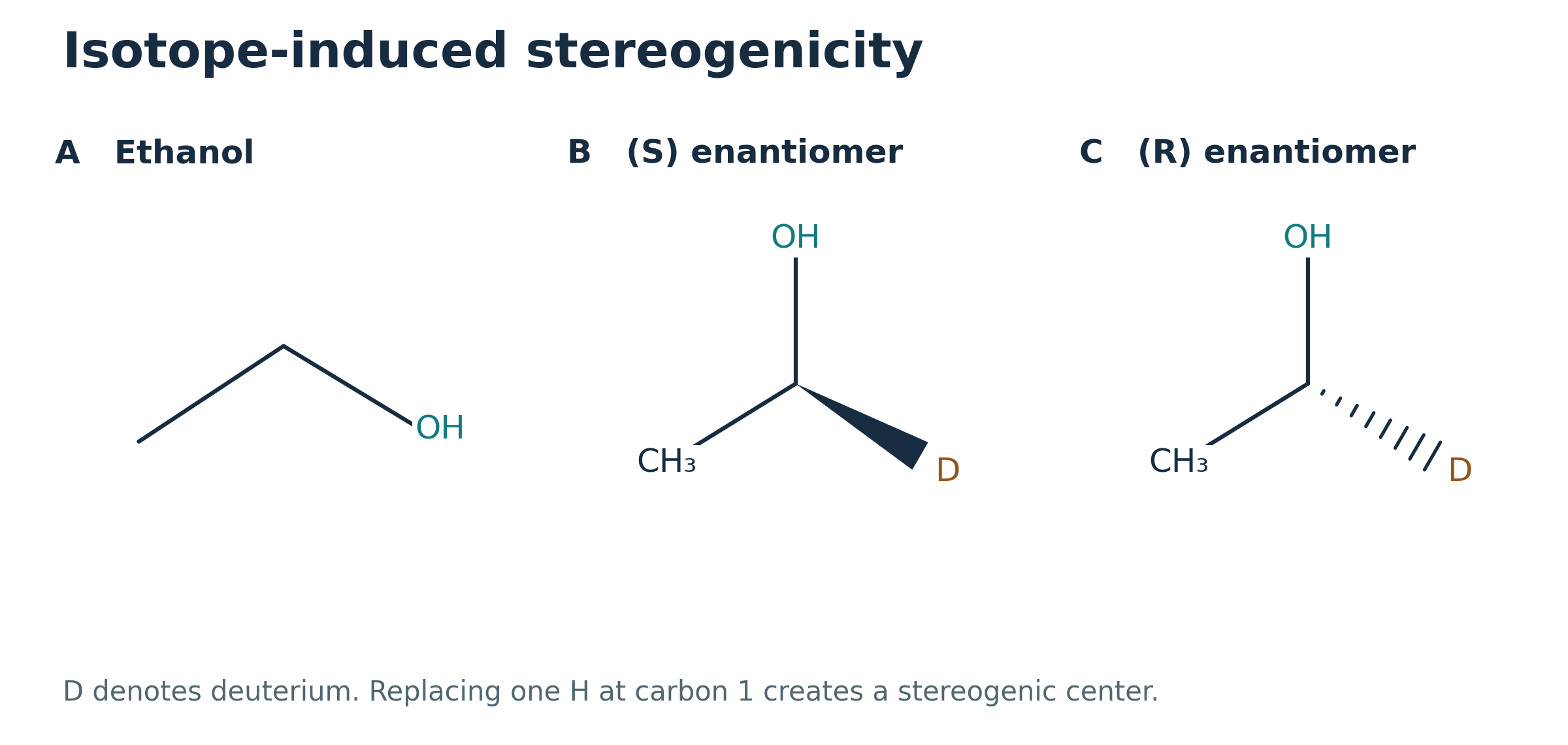}{Isotope-induced stereogenicity}
\noindent\chemcode{CCO<sep>\\C\esmark{[C@H]([2H])}O<sep>\\C\esmark{[C@@H]([2H])}O<sep>}\par
\smallskip
\noindent Whereas unsubstituted ethanol is achiral, replacing one methylene hydrogen at C1 with deuterium (\texttt{[2H]}) creates a tetrahedral stereocenter whose $S$ and $R$ enantiomers are encoded directly in \texttt{BASE}.
\end{minipage}

\end{document}